\documentclass[10pt,twocolumn,letterpaper]{article}

\usepackage[pagenumbers]{cvpr} 

\newif\ifwithsupp
\withsupptrue

\usepackage[T1]{fontenc}
\usepackage{array,tabularx}
\usepackage{tikz}
\usetikzlibrary{arrows.meta,positioning,fit,calc}
\newcommand{\bench}{ALiBi-Bench}

\newcolumntype{Y}{>{\raggedright\arraybackslash}X}

\newlength{\placeholderw}\newlength{\placeholdertw}

\usepackage{pgfplots}
\pgfplotsset{compat=1.18}

\pgfplotsset{
  dummy/.style={after end axis/.append code={\node[text=blue!40,font=\sffamily\bfseries\large,rotate=15]
    at (rel axis cs:0.5,0.5) {DUMMY VALUES};}},
  resultplot/.style={dummy,width=0.92\columnwidth,height=40mm,scale only axis=false,
    font=\scriptsize,tick label style={font=\scriptsize},label style={font=\scriptsize},
    ymajorgrids,grid style={gray!25},ymin=0,ymax=100,ylabel={F1@0.5 (\%)},
    legend style={font=\scriptsize,at={(0.5,1.06)},anchor=south,legend columns=4,draw=none,
      /tikz/every even column/.append style={column sep=3pt}},
    every axis plot/.append style={thick}},
  prop/.style={color=cvprblue,mark=*,mark size=1.3pt},
  open/.style={color=orange!85!black,mark=square*,mark size=1.3pt},
  human/.style={color=black!60,mark=triangle*,mark size=1.5pt},
  chance/.style={color=black!45,dashed,mark=none,thin},
}
\newcommand{\proposed}{\bench}

\pgfplotsset{
  dummy/.append style={axis line style={blue},tick style={blue},
    tick label style={color=blue},label style={color=blue},title style={color=blue},
    legend style={text=blue},nodes near coords style={text=blue}},
  prop/.append style={color=blue},open/.append style={color=blue,dashed},
  human/.append style={color=blue,densely dotted},chance/.append style={color=blue}
}

\makeatletter
\g@addto@macro\normalsize{%
  \setlength{\abovedisplayskip}{3pt}\setlength{\belowdisplayskip}{3pt}%
  \setlength{\abovedisplayshortskip}{3pt}\setlength{\belowdisplayshortskip}{3pt}}
\makeatother

\definecolor{cvprblue}{rgb}{0.21,0.49,0.74}
\usepackage[pagebackref,breaklinks,colorlinks,allcolors=cvprblue]{hyperref}

\def\confName{CVPR}
\def\confYear{2027}

\title{\iftoggle{cvprfinal}{\raisebox{-0.32\height}{\includegraphics[height=1.9em]{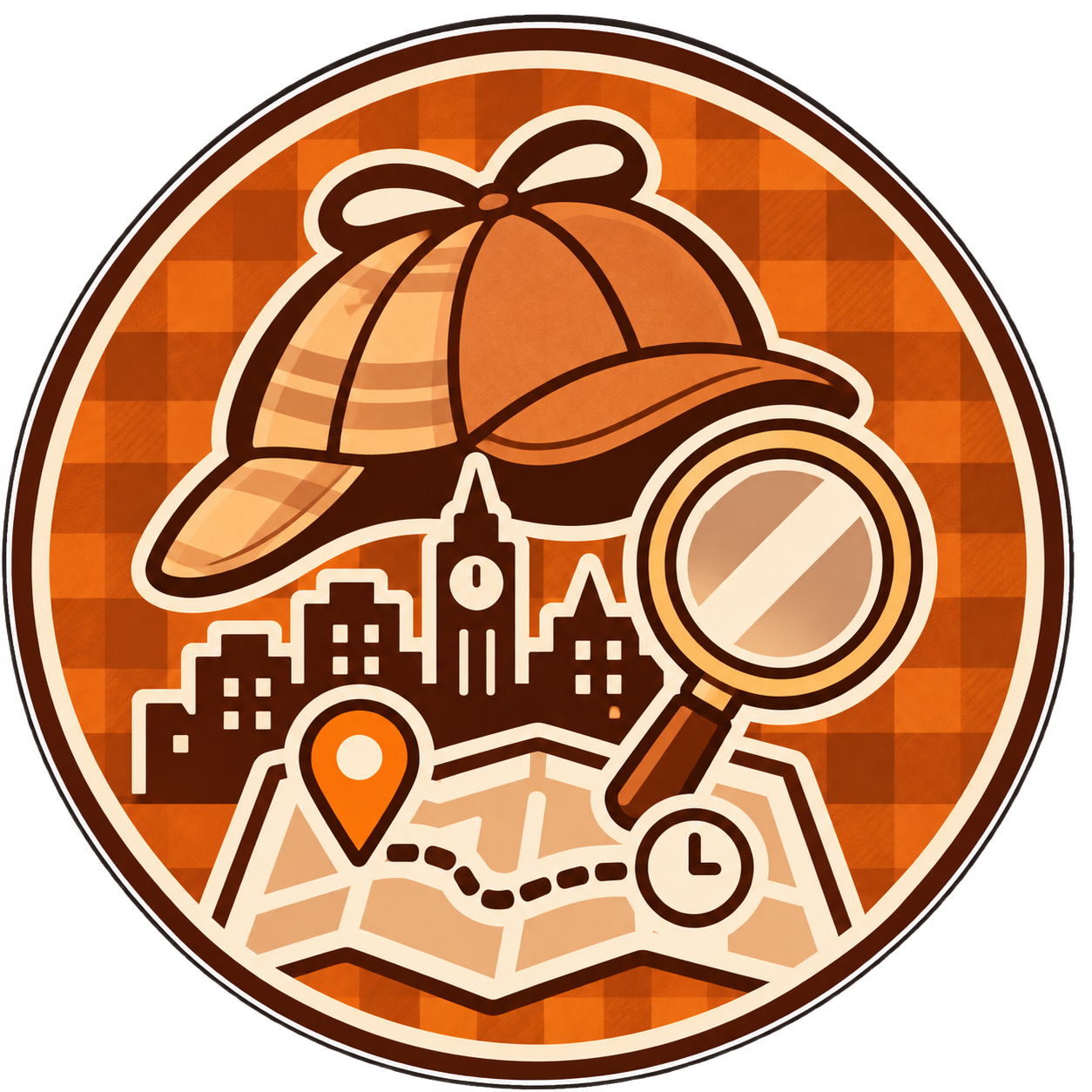}}\hspace{0.15em}}{}ALiBi-Bench: Activity-Linked Inter-location Benchmark\protect\\for Compositional Geo-Temporal Grounding in Urban Scenes}
\author{
Kei Katsumata$^{1*}$ \quad Hina Kogure$^{1*}$ \quad Komei Sugiura$^{1}$ \quad Taiki Miyanishi$^{2,1}$\\
$^{1}$Keio University \quad $^{2}$The University of Tokyo\\
{\tt\small \{ke59ka77, hina.chick1717, komei.sugiura\}@keio.jp, taiki.miyanishi@weblab.t.u-tokyo.ac.jp}
}

\begin{document}
\twocolumn[{%
\renewcommand\twocolumn[1][]{#1}%
\maketitle
\begin{center}
\captionsetup{type=figure}
\vspace{-6mm}
\includegraphics[width=0.93\textwidth]{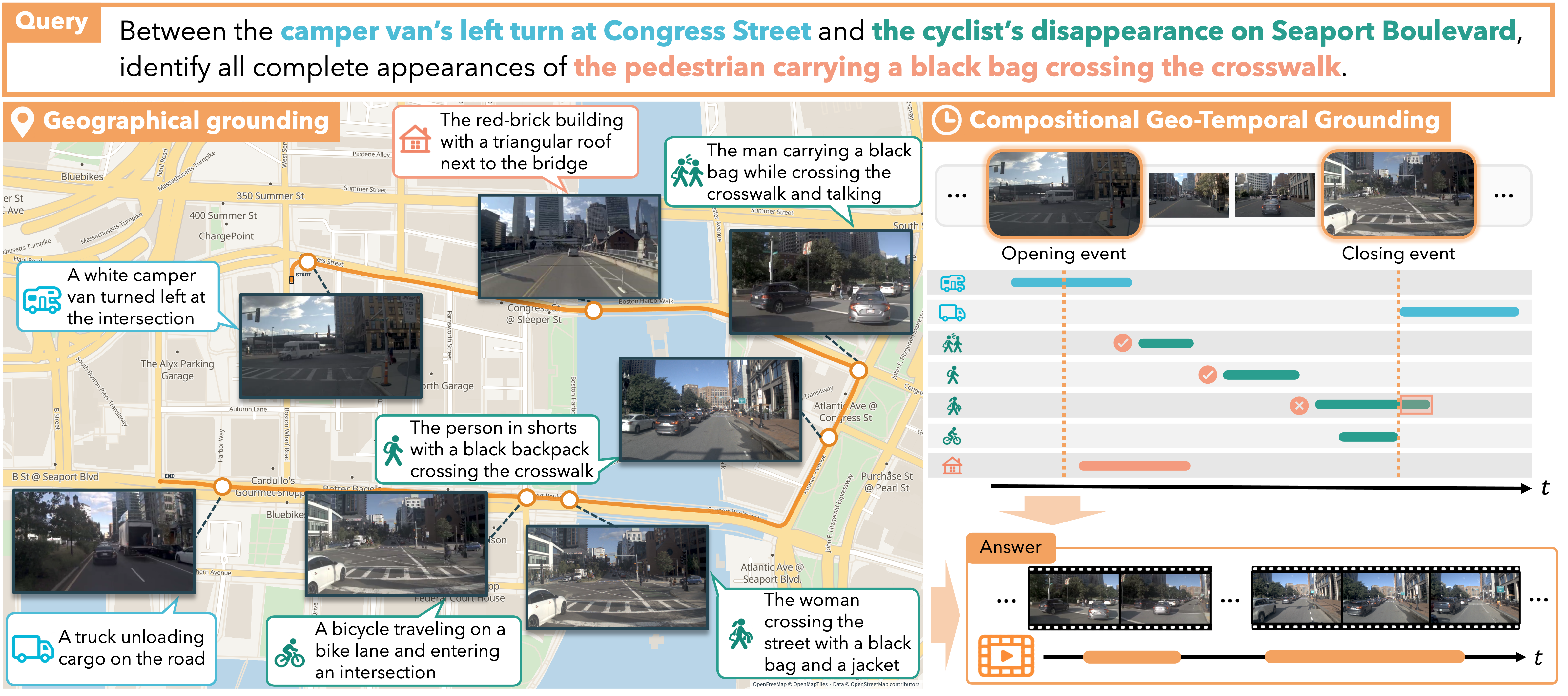}
\vspace{-3mm}
\captionof{figure}{\textbf{Overview of compositional geo-temporal grounding in ALiBi-Bench.}
The benchmark evaluates whether models can integrate geographic evidence across locations with event-defined temporal constraints to retrieve all qualifying activity intervals. n this example, multiple geographically grounded events define a temporal window, within which only complete appearances of the pedestrian crossing the crosswalk. $\checkmark$ and $\times$ indicate qualifying and excluded occurrences, respectively, including appearances that cross the window boundaries.}
\label{fig:teaser}
\end{center}

}]
\iftoggle{cvprfinal}{{\renewcommand{\thefootnote}{*}\footnotetext{Equal contribution.}}}{}

\begin{abstract}
We introduce ALiBi-Bench to evaluate an underexplored capability in video understanding: composing spatial and temporal evidence to retrieve all qualifying activity occurrences in city-scale videos.
We formalize this task as compositional geo-temporal grounding, which requires resolving spatial references, reasoning over related events and states to determine which occurrences qualify, and retrieving all activity occurrences that satisfy these conditions.
Given a video, a map, and a query, a model returns every time interval in which the queried activity satisfies the specified conditions.
ALiBi-Bench comprises 3,509 queries over 457 city-scale videos totaling 69.0 hours, and 79.7\% of the queries require reasoning about the road network or across different locations.
To better distinguish the capabilities of current multimodal large language models (MLLMs) and expose their limitations, we propose failure-driven iterative refinement for meta-harness-based query generation (FiRM).
FiRM grounds queries in a 4D scene graph and a map and refines reusable generation procedures through evidence checks and solver failures, which yields harder queries with fewer invalid cases.
Even the two strongest MLLMs, Claude Fable 5.2 and GPT-6 Astra, return all qualifying intervals with temporal IoU of at least 0.5 and no extra intervals for only 48.2\% and 40.2\% of queries, respectively, compared with 89.0\% for human annotators.
Our analysis shows that accuracy falls when a query relates different locations, and the drop is largest when a temporal selection depends on this geographic reference.
Models also locate a referred activity far more often than they select the occurrences that satisfy an event-defined window, and accuracy further decreases with more reasoning steps.
These findings indicate that current MLLMs struggle to compose geographic and temporal evidence.
Our project page is available at \url{https://alibibenchprojectpage.vercel.app/}.
\end{abstract}

\vspace{-5mm}
\section{Introduction}
\label{sec:intro}
\vspace{-2mm}

\providecommand{\yes}{\ensuremath{\checkmark}}
\providecommand{\no}{\ensuremath{\times}}

\begin{table*}[t]
  \centering
  \caption{\textbf{Comparison of \bench\ with representative video understanding benchmarks.} Spatial scope denotes the geographic extent of evaluation. Geographic references denote queries that relate the video to locations on a map, such as roads, landmarks, and routes. Event-defined conditions denote queries that restrict the qualifying moments by a temporal relation to other observed events. Exhaustive retrieval denotes that every qualifying interval must be returned and that the answer may be empty.}
  \label{tab:benchmark_comparison}
  \vspace{-3mm}
  \resizebox{\textwidth}{!}{%
    \begin{tabular}{lllrrrccc}
      \toprule
      \multicolumn{3}{c}{Benchmark characteristics} &
      \multicolumn{3}{c}{Dataset statistics} &
      \multicolumn{3}{c}{Task requirements} \\
      \cmidrule(lr){1-3}
      \cmidrule(lr){4-6}
      \cmidrule(lr){7-9}
      Benchmark & Task & Spatial scope &
      Videos & Queries & Total (h) &
      \shortstack{Geographic\\references} &
      \shortstack{Event-defined\\conditions} &
      \shortstack{Exhaustive\\retrieval} \\
      \midrule
      MomentSeeker~\cite{momentseeker}
        & Temporal Grounding & Scene-level
        & 268 & 1,800 & 89.5
        & \no & \no & \no \\
      CoMET-Bench~\cite{cometbench}
        & Compositional Temporal Grounding & Scene-level
        & 600 & 2,789 & 338.1
        & \no & \yes & \yes \\
      MultiHop-EgoQA~\cite{multihop_egoqa}
        & Video QA + Temporal Grounding & Scene-level
        & 360 & 1,080 & 18.0
        & \no & \yes & \no \\
      CaST-Bench~\cite{cast_bench}
        & Video QA & Scene-level
        & 1,015 & 2,066 & 3.9
        & \no & \no & \no \\
      GTR-Bench~\cite{gtr_bench}
        & Geo-Temporal Reasoning & City-scale
        & 364 & 420 & 1.1
        & \yes & \no & \no \\
      KilometerVision~\cite{kilometervision}
        & Video QA & City-scale
        & 54 & 986 & 24.1
        & \yes & \no & \no \\
      \midrule
      \textbf{ALiBi-Bench}
        & \textbf{Compositional Geo-Temporal Grounding}
        & \textbf{City-scale}
        & \textbf{457} & \textbf{3,509} & \textbf{69.0}
        & \yes & \yes & \yes \\
      \bottomrule
    \end{tabular}%
  }
  \vspace{-6mm}
\end{table*}

Spatial and temporal reasoning is essential for relating entities, locations, and events across visual observations. Recent benchmarks increasingly evaluate these capabilities in multimodal large language models (MLLMs), ranging from indoor environments~\cite{vsi,mmsivideo} to city-scale scenes~\cite{kilometervision,gtr_bench}. 
In city-scale videos, grounding activities requires combining geographic references and temporal constraints across observations. As the camera moves through a city, it encounters multiple candidate entities and may revisit previously observed locations, making geographic context important for identifying the intended referent.
As illustrated in Fig.~\ref{fig:teaser}, a query may identify a target through its relationship to a landmark or a revisited location, while other observed events and states determine which of its activity occurrences qualify, for example by bounding a temporal window.
Answering such queries requires MLLMs to resolve these references and retrieve every qualifying activity occurrence.

Existing benchmarks provide only a partial assessment of this capability.
Event-centric benchmarks evaluate reasoning over multiple events~\cite{cometbench,multihop_egoqa,cast_bench}, including exhaustive occurrence retrieval in CoMET-Bench~\cite{cometbench}, while city-scale benchmarks relate observations to maps, landmarks, and routes~\cite{gtr_bench,kilometervision}.
These evaluations leave open how reliably MLLMs can use geographic references to resolve targets and events, then apply event-derived temporal constraints to recover every qualifying activity occurrence.
A model that handles each ability in isolation may still fail to compose them, which separate evaluations cannot reveal.

We formalize this capability as \emph{compositional geo-temporal grounding} and introduce \bench{}, which comprises 3,509 queries over 457 city-scale videos totaling 69.0 hours.
The task requires resolving spatial references to identify targets and applying temporal conditions to select their activity occurrences.
These conditions may involve event-defined windows, ordinal positions, or combinations of states.
Models return the complete set of activity intervals satisfying the query.

To better distinguish the capabilities of current MLLMs and expose their limitations in compositional geo-temporal grounding, a benchmark requires challenging queries with verifiable answers. Constructing such queries manually is labor-intensive for long city-scale videos, while fixed automated pipelines cannot adapt their generation rules based on verification results and solver failures. We therefore propose \emph{failure-driven iterative refinement for meta-harness-based query generation} (FiRM), which builds on Meta-Harness~\cite{metaharness} to refine reusable query-generation procedures rather than individual queries. FiRM leverages a 4D scene graph and map to construct verifiable queries and iteratively updates its generation strategy and executable pipeline through evidence checks and solver feedback.

Experiments on 15 models show where current MLLMs fail.
Even the two strongest models, Claude Fable 5.2 and GPT-6 Astra, return the complete answer set at temporal IoU 0.5 for only 48.2\% and 40.2\% of the queries, whereas human annotators reach 89.0\% on a 200-query subset on which Fable reaches 39.5\%.
Our analysis yields three findings.
First, accuracy decreases as queries compose more reasoning steps.
Second, models locate a referred activity far more often than they select the occurrences that satisfy an event-defined window, at 64.5\% versus 35.5\% under full containment.
Third, relating observations across locations is hardest when a temporal selection depends on it, where accuracy on window-based queries falls from 50.0\% to 33.1\%.

Our main contributions are summarized as follows:
\begin{itemize}
\item We introduce \bench, a benchmark for compositional geo-temporal grounding with temporal conditions defined by events and states and exhaustive activity retrieval with 3,509 queries over 457 city-scale videos.

\item We propose FiRM, a meta-harness-based framework that refines reusable query-generation procedures through evidence checks and solver feedback, using a 4D scene graph and map to generate challenging yet verifiable queries.

\item We demonstrate that FiRM generates more challenging queries with fewer invalid cases than variants without meta-harness refinement or structured spatial context.

\item We show that current MLLMs fail specifically at composition: accuracy drops with the number of reasoning steps, with window relations, and when a temporal selection depends on cross-location references.

\end{itemize}

\vspace{-3mm}
\section{Related Work}
\label{sec:related}
\vspace{-3mm}
\paragraph{Temporal grounding and video reasoning.}
\label{sec:related-tg}
\label{sec:related-me}
Temporal grounding localizes the moment that a query describes, and it has been studied through moment retrieval~\cite{tall,didemo,qvhighlights,ego4d_nlq,momentseeker}, dense event captioning~\cite{anet_captions}, and video LLMs~\cite{timechat,vtimellm}.
Most benchmarks assume one target moment per query, and recent ones add absent or multiple targets~\cite{na_vmr,next_vmr} and dependencies across segments~\cite{tempo}.
Video QA benchmarks evaluate causal and temporal reasoning~\cite{next_qa,star,rextime,nextgqa}, long-video understanding and perception~\cite{vrbench,egoschema,videomme,perception_test,mvbench}, and compositional reasoning~\cite{agqa,anetqa,agqa_decomp,perceptioncomp,multihop_egoqa}.
Table~\ref{tab:benchmark_comparison} shows a comparison of \bench\ with representative benchmarks.
The closest to ours are CoMET-Bench, which retrieves all occurrences that satisfy compositional conditions~\cite{cometbench}, and CaST-Bench, which localizes causal evidence chains~\cite{cast_bench}.
However, these benchmarks use scene-level videos and do not involve geographic references.

\vspace{-4mm}
\paragraph{Spatial and urban scene understanding.}
\label{sec:related-spatial}
Spatial understanding has been evaluated in indoor scenes through 3D grounding and question answering~\cite{scanrefer,scanqa,sqa3d,msqa} and in videos through spatial reasoning benchmarks~\cite{vsi,mmsivideo,spacevista,dynbench}, with scene graphs and 4D reconstructions representing entities over time~\cite{action_genome,dsg,stitch4d}.
In urban scenes, driving datasets provide large-scale sensor recordings~\cite{kitti,nuscenes,nuplan}, and language tasks address driving and city-scale settings~\cite{nuscenesqa,nuplanqa,drivelm,aiscream,strideqa,cityrefer,gennav,citynav}.
KilometerVision and GTR-Bench are the closest to ours, as they relate observations to landmarks, routes, and maps~\cite{kilometervision,gtr_bench}.
However, they pose multiple-choice or forecasting questions and do not retrieve activity intervals from the video.
As shown in Table~\ref{tab:benchmark_comparison}, only \bench\ combines geographic references, event-defined conditions, and exhaustive retrieval.

\definecolor{exTgt}{rgb}{0.70,0.10,0.45}
\definecolor{exEvt}{rgb}{0.85,0.40,0.00}
\definecolor{exAct}{rgb}{0.00,0.52,0.25}
\definecolor{qtsel}{HTML}{2B9E8F}
\definecolor{qtwin}{HTML}{8391B5}
\newcommand{\exT}[1]{\textcolor{exTgt}{\textbf{#1}}}
\newcommand{\exE}[1]{\textcolor{exEvt}{\textbf{#1}}}
\newcommand{\exA}[1]{\textcolor{exAct}{\textbf{#1}}}
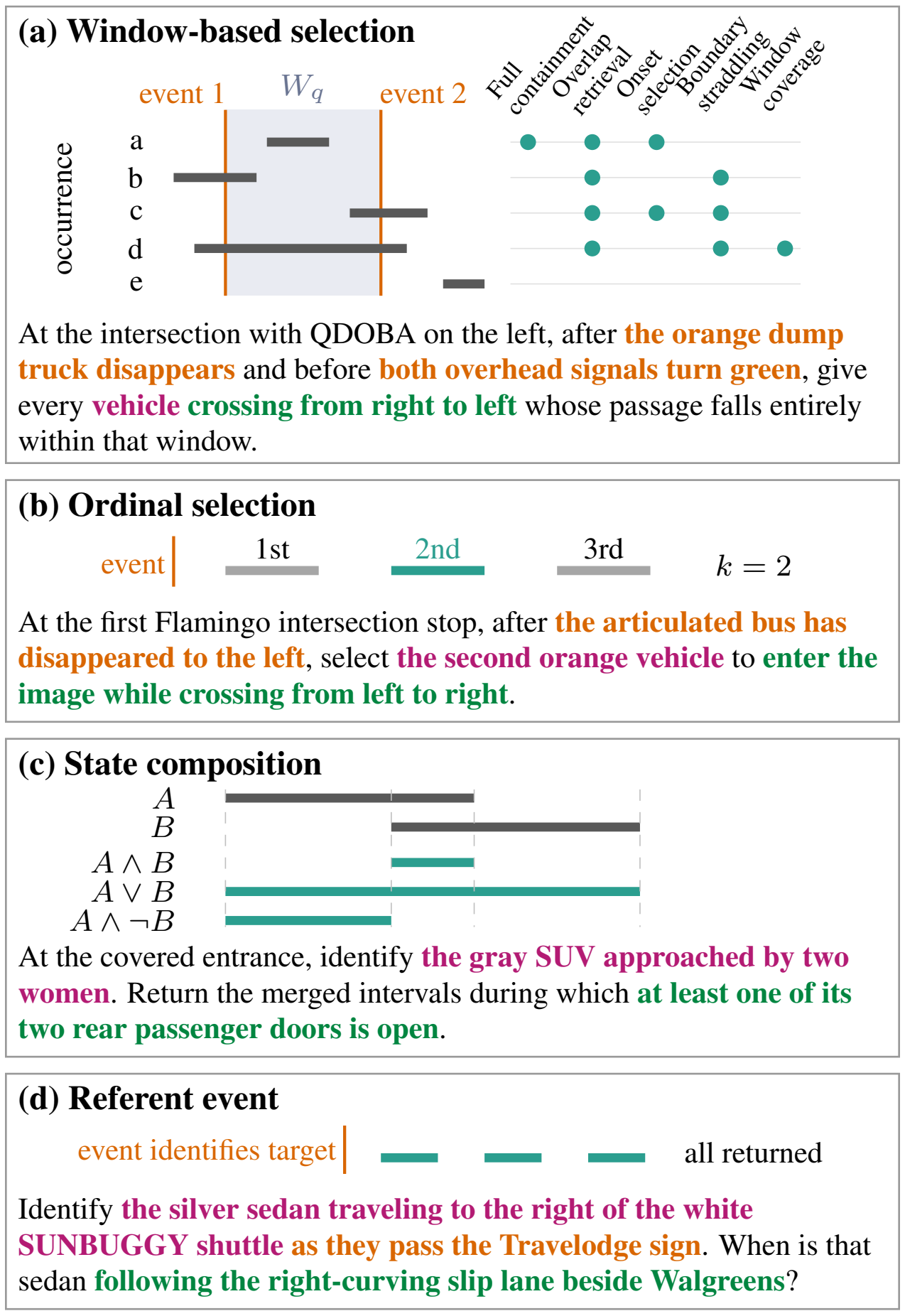
\begin{figure}[t]
\raggedright
\newcommand{\qtocc}[4]{\draw[#1,line width=2.4pt] (#2,#4)--(#3,#4);}
\newcommand{\qtquery}[1]{\par\vspace{1pt}{\footnotesize #1\par}}
\newcommand{\qtpanel}[1]{\par\noindent{\setlength{\fboxsep}{3pt}\setlength{\fboxrule}{.5pt}\fcolorbox{black!40}{white}{\begin{minipage}{\dimexpr\columnwidth-2\fboxsep-2\fboxrule\relax}\raggedright #1\end{minipage}}}\par\vspace{3pt}}
\qtpanel{%
{\small\textbf{(a) Window-based selection}}\par
\vspace{-5mm}
\begin{tikzpicture}[x=.965cm,y=1cm,font=\footnotesize]
\path[use as bounding box] (0,-1.62) rectangle (8.2,1.22);
\fill[qtwin!18] (2.0,.18) rectangle (3.5,-1.55);
\draw[exEvt,line width=.8pt] (2.0,.18)--(2.0,-1.55) (3.5,.18)--(3.5,-1.55);
\node[text=exEvt,anchor=south east,inner sep=1pt] at (2.05,.2) {event 1};
\node[text=exEvt,anchor=south west,inner sep=1pt] at (3.45,.2) {event 2};
\node[text=qtwin!80!black,anchor=south,inner sep=1pt] at (2.75,.2) {$W_q$};
\foreach \l/\a/\b/\y in {a/2.4/3.0/-.12,b/1.5/2.3/-.45,c/3.2/3.95/-.78,d/1.7/3.75/-1.11,e/4.1/4.5/-1.44}{
\qtocc{black!65}{\a}{\b}{\y}
\node[anchor=east,inner sep=1pt] at (1.25,\y) {\l};
\draw[black!12,line width=.3pt] (4.75,\y)--(7.55,\y);}
\node[anchor=east,inner sep=1pt,rotate=90] at (.45,-.08) {occurrence};
\foreach \x/\t in {4.92/{Full\\containment},5.54/{Overlap\\retrieval},6.16/{Onset\\selection},6.78/{Boundary\\straddling},7.40/{Window\\coverage}}{
\node[anchor=south west,rotate=50,inner sep=1pt,align=left,font=\fontsize{6.5}{6.6}\selectfont] at (\x-.1,.06) {\t};}
\foreach \x/\y in {4.92/-.12, 5.54/-.12,5.54/-.45,5.54/-.78,5.54/-1.11, 6.16/-.12,6.16/-.78, 6.78/-.45,6.78/-.78,6.78/-1.11, 7.40/-1.11}{
\fill[qtsel] (\x,\y) circle (2.1pt);}
\end{tikzpicture}
\qtquery{At the intersection with QDOBA on the left, after \exE{the orange dump truck disappears} and before \exE{both overhead signals turn green}, give every \exT{vehicle} \exA{crossing from right to left} whose passage falls entirely within that window. }}
\qtpanel{%
{\small\textbf{(b) Ordinal selection}}\par
\begin{tikzpicture}[x=.965cm,y=1cm,font=\footnotesize]
\path[use as bounding box] (0,-.2) rectangle (8.2,.42);
\draw[exEvt,line width=.8pt] (1.5,.32)--(1.5,-.15);
\node[text=exEvt,anchor=east,inner sep=2pt] at (1.5,.05) {event};
\qtocc{black!35}{2.0}{2.9}{0}\qtocc{qtsel}{3.6}{4.5}{0}\qtocc{black!35}{5.2}{6.1}{0}
\node[anchor=south,inner sep=2pt] at (2.45,.03) {1st};
\node[anchor=south,inner sep=2pt,text=qtsel] at (4.05,.03) {2nd};
\node[anchor=south,inner sep=2pt] at (5.65,.03) {3rd};
\node[anchor=west] at (6.6,.05) {$k=2$};
\end{tikzpicture}
\qtquery{At the first Flamingo intersection stop, after \exE{the articulated bus has disappeared to the left}, select \exT{the second orange vehicle} to \exA{enter the image while crossing from left to right}. }}
\qtpanel{%
{\small\textbf{(c) State composition}}\par
\begin{tikzpicture}[x=.965cm,y=1cm,font=\footnotesize]
\path[use as bounding box] (0,-1.2) rectangle (8.2,.12);
\foreach \l/\a/\b/\y/\c in {$A$/2.0/4.4/0/black!65,$B$/3.6/6.0/-.27/black!65,$A\wedge B$/3.6/4.4/-.6/qtsel,$A\vee B$/2.0/6.0/-.87/qtsel,$A\wedge\neg B$/2.0/3.6/-1.14/qtsel}{
\qtocc{\c}{\a}{\b}{\y}
\node[anchor=east,inner sep=2pt] at (1.6,\y) {\l};}
\draw[black!25,line width=.3pt,dashed] (2.0,.08)--(2.0,-1.2) (3.6,.08)--(3.6,-1.2) (4.4,.08)--(4.4,-1.2) (6.0,.08)--(6.0,-1.2);
\end{tikzpicture}
\qtquery{At the covered entrance, identify \exT{the gray SUV approached by two women}. Return the merged intervals during which \exA{at least one of its two rear passenger doors is open}. }}
\qtpanel{%
{\small\textbf{(d) Referent event}}\par
\begin{tikzpicture}[x=.965cm,y=1cm,font=\footnotesize]
\path[use as bounding box] (0,-.2) rectangle (8.2,.36);
\draw[exEvt,line width=.8pt] (3.15,.3)--(3.15,-.15);
\node[text=exEvt,anchor=east,inner sep=2pt] at (3.15,.05) {event identifies target};
\qtocc{qtsel}{3.5}{4.05}{0}\qtocc{qtsel}{4.5}{5.05}{0}\qtocc{qtsel}{5.5}{6.05}{0}
\node[anchor=west] at (6.3,.05) {all returned};
\end{tikzpicture}
\qtquery{Identify \exT{the silver sedan traveling to the right of the white SUNBUGGY shuttle} \exE{as they pass the Travelodge sign}. When is that sedan \exA{following the right-curving slip lane beside Walgreens}? }}
\vspace{-3mm}
\caption{\textbf{Query types in \bench.} Schematic timelines illustrate the selection rule of each category. (a) Dots indicate which occurrences a--e each window-based type returns for window $W_q$. (b) The $k$-th qualifying occurrence is returned. (c) The intervals in which a combination of the conditions $A$ and $B$ holds are returned. (d) All occurrences by the target identified through an event are returned. Colors mark \exT{target}, \exE{events}, and \exA{activity}.}
\label{fig:benchmark-examples}
\vspace{-6mm}
\end{figure}

\vspace{-4mm}
\paragraph{Automated benchmark construction.}
Benchmarks have been constructed automatically from structured annotations through programmatic question generation~\cite{gqa,agqa,nuscenesqa} and with language models that derive data from symbolic visual representations, knowledge graphs, and images~\cite{autobench,sokbench,mmig}.
Others transform questions~\cite{benchmark_self_evolving,autoevoeval}, search dataset descriptions with model feedback~\cite{autobencher}, or build tasks through exploration with validated trajectories~\cite{trace}.
Meta-Harness searches over executable harnesses~\cite{metaharness}, and MetaBench-Harness applies harness refinement to benchmark generation for programming and mathematics, where answers are checked by execution~\cite{metabench_harness}.
Video queries have no executable checker, so FiRM builds on Meta-Harness and grounds queries in a 4D scene graph and map, making spatial references, temporal constraints, and answers verifiable.

\vspace{-3mm}
\section{\bench}
\label{sec:task}
\begin{figure*}[t]
    \centering
    \includegraphics[width=0.9\textwidth]{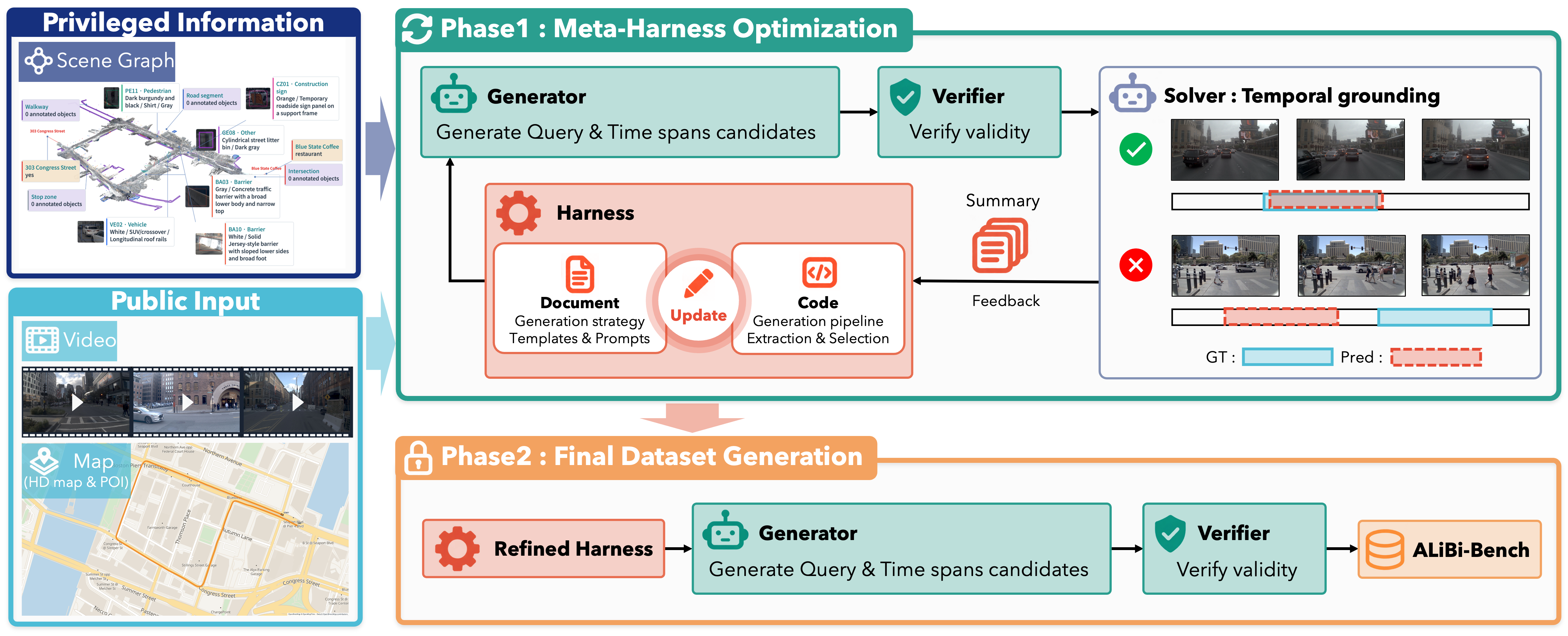}
    \vspace{-4mm}
    \caption{\textbf{Overview of FiRM.} \textbf{Phase 1:} a generator proposes query candidates through the current harness from the video, the map and the privileged 4D scene graph. A verifier checks them, a solver answers them from the video and map only, and its failures are used to refine the harness. \textbf{Phase 2:} the frozen harness generates the verified queries that form \proposed{}.}
    \label{fig:framework}
    \vspace{-7mm}
\end{figure*}

\bench\ is a benchmark for compositional geo-temporal grounding in city-scale driving videos.
It comprises 3,509 queries over 457 videos totaling 69.0 hours.

\vspace{-2mm}
\subsection{Task Formulation}
\label{sec:task-def}
\vspace{-1mm}
\paragraph{Problem setup.}
We formulate compositional geo-temporal grounding as interval-set retrieval from a long urban video and its map.
An instance is a triplet $(V,M,Q)$, where $V$, $M$, and $Q$ denote a front-camera driving video, the corresponding map, and a natural-language query, respectively.
The answer is the set of all intervals that satisfy the conditions of $Q$:
\begin{equation}
\mathcal{G}(V,M,Q)=\{[s_i,e_i]\}_{i=1}^{N},
\label{eq:answer-set}
\end{equation}
where $s_i$ and $e_i$ denote the start and end times of the $i$-th qualifying interval in seconds.
Given $(V,M,Q)$, a model predicts an interval set $\hat{\mathcal{G}}=\{[\hat s_j,\hat e_j]\}_{j=1}^{\hat N}$, which is compared with $\mathcal{G}$.
If a single interval sufficed, a model could succeed by finding one salient occurrence without checking the others.
We therefore require the complete set, including an empty set when no occurrence satisfies the query.

\vspace{-4mm}
\paragraph{Query structure.}
Each query specifies a target, an activity to ground, and a selection operation that determines which intervals qualify.
The target is identified through spatial and geographic references, which we group into three types by the geographic reasoning they require.
Local queries need at most the layout of the camera view or one named landmark.
Road-layout queries use the road network at one location, such as the junction type, signal control, or a turn onto a named road.
Cross-location queries relate entities or events at different locations or visits, such as a route.

Fig.~\ref{fig:benchmark-examples} illustrates the query types with schematic timelines.
The selection operations define ten query types across four categories, with their formal selection criteria provided in the supplementary material.
Window-based selection relates each activity occurrence $[s,e]$ to a window $W_q=[w_s,w_e]$ defined by boundary events, where the subscripts $s$ and $e$ indicate start and end times, respectively.
Full containment returns the occurrences that lie entirely within the window, overlap retrieval those that overlap it, onset selection those that start within it, boundary straddling those that cross one of its boundaries, and window coverage those that span it.
Each selected occurrence is returned in full, without clipping.
Ordinal selection returns the $k$-th occurrence that satisfies the stated conditions.
State composition returns the intervals during which a combination of two stated conditions holds, namely their intersection, union, or difference.
Referent-event queries identify the target through an observed event and return all occurrences of the activity.
Fig.~\ref{fig:benchmark-examples}(a) shows how the five window-based types select different occurrences for the same window.

\begin{figure*}[t]
\centering
\newcommand{\statlabel}[1]{\par\vspace{0.5mm}{\footnotesize #1}}
\begin{minipage}[b]{0.43\textwidth}\centering
\includegraphics[width=\linewidth]{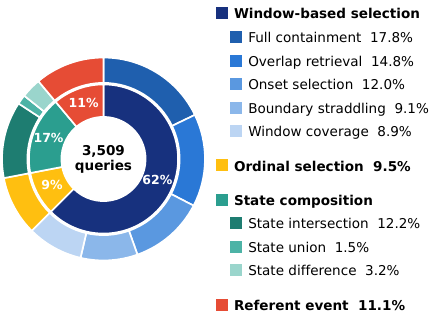}
\statlabel{(a) Query types}
\end{minipage}\hfill
\begin{minipage}[b]{0.55\textwidth}\centering
\begin{minipage}[b]{0.49\linewidth}\centering
\includegraphics[width=\linewidth]{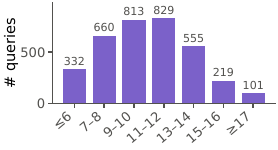}
\statlabel{(b) Reasoning steps per query}
\end{minipage}\hfill
\begin{minipage}[b]{0.49\linewidth}\centering
\includegraphics[width=\linewidth]{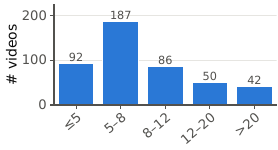}
\statlabel{(c) Video duration (min)}
\end{minipage}\par\vspace{0mm}
\begin{minipage}[b]{0.49\linewidth}\centering
\includegraphics[width=\linewidth]{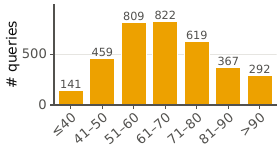}
\statlabel{(d) Query length (words)}
\end{minipage}\hfill
\begin{minipage}[b]{0.49\linewidth}\centering
\includegraphics[width=\linewidth]{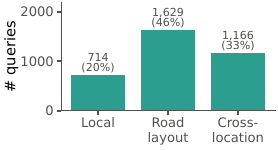}
\statlabel{(e) Geographic query types}
\end{minipage}
\end{minipage}
\vspace{-2mm}
\caption{\textbf{Statistics of \bench.} (a) Query types, where the inner ring shows the four categories. (b) Number of reasoning steps that a query requires. (c) Video duration. (d) Query length. (e) Geographic query types defined in Sec.~\ref{sec:task-def}.}
\label{fig:dataset-stats}
\vspace{-6mm}
\end{figure*}

\vspace{-2mm}
\subsection{Dataset Construction}
\label{sec:method}
\vspace{-1mm}
\bench\ requires challenging queries with verifiable answers, and composing spatial references, event-defined temporal constraints, and exhaustive activity retrieval over long videos is labor-intensive.
A fixed generation pipeline avoids this cost but cannot adapt its rules to verification results and solver failures, which yields more invalid and easier queries.
To address this issue, we construct \bench\ with \emph{failure-driven iterative refinement for meta-harness-based query generation} (FiRM), an evidence-grounded framework that refines the generation procedure itself rather than individual queries or model weights.
Fig.~\ref{fig:framework} shows the overview of FiRM.
Building on Meta-Harness~\cite{metaharness}, FiRM refines the harness, which is the program that governs query generation.
The harness comprises a generation strategy that defines seed templates and prompts and a generation pipeline that extracts and selects candidate targets, events, and activities.
Phase~1 refines the harness through evidence checks and solver failures, and Phase~2 generates the benchmark with the frozen harness.

\vspace{-5mm}
\paragraph{Generation inputs.}
FiRM grounds every query in structured evidence, following scene-graph-based question generation~\cite{gqa,agqa,nuscenesqa}.
A generator that sees only the video cannot check which entity is meant or when an event occurs, so its queries may be ambiguous and their answers unverifiable.
We therefore provide the generator with two public inputs, the video and the map, and one privileged input, a 4D scene graph.
The map contains HD-map elements and OpenStreetMap points of interest.
The annotation-derived scene graph maintains entity identities across observations and records their time-dependent states and relations, together with supporting visual evidence.
These representations allow the generator to identify targets through spatial and relational references, define temporal windows using observed events, and verify query conditions against the underlying evidence.
In contrast, the solver in FiRM and all evaluated models receive only the public inputs and must infer these relations and events from the video and map.
Details of the 4D scene graph construction are provided in the supplementary material.

\vspace{-4mm}
\paragraph{Objective.}
Meta-Harness~\cite{metaharness} searches for the harness that maximizes the expected reward of the model it wraps on a task distribution.
Rewarding difficulty alone would favor invalid or ambiguous queries, and rewarding validity alone would favor easy ones.
We therefore reward a candidate only when it is valid and a solver fails on it.
Here the harness wraps a fixed query generator $G$, and a harness $\mathcal H$ induces a distribution $p_G(\mathcal H,v)$ over candidates $q$ for a video $v\sim\mathcal V$, each consisting of a query and its answer time spans. Each candidate receives the reward
\begin{equation}
r(q,v)=\mathrm{valid}(q,v)\,\big(1-\mathrm{acc}_S(q,v)\big),
\label{eq:firm-reward}
\end{equation}
where $\mathrm{valid}$ is the verifier's decision that $q$ is grounded in the video, map, and scene graph and is unambiguous and answerable, and $\mathrm{acc}_S$ is the grounding accuracy of a separate solver $S$ that answers from the video and map only.
FiRM then seeks the harness $\mathcal H^{*}$ that maximizes the expected reward $\mathbb E_{v\sim\mathcal V,\,q\sim p_G(\mathcal H,v)}[r(q,v)]$.
Unlike the Meta-Harness objective, this reward is earned by the failure of a separate solver rather than by the wrapped model itself.
A solver that shared the generator's context could use the scene graph or the construction record, and its accuracy would not reflect the benchmark setting.

\vspace{-4mm}
\begin{table*}[t]
\centering\footnotesize
\caption{\textbf{Quantitative comparison of models on \bench.} All models receive the video and the map, and the human reference uses a 200-query subset. Viol.\ denotes the fraction of predicted intervals on full-containment queries that fall outside the event window. Models are grouped by family, with families and models ordered by GAcc@0.5. The best and second-best scores are in \textbf{bold} and \underline{underlined}.}
\label{tab:benchmark-results}
\vspace{-3mm}
\setlength{\tabcolsep}{4.5pt}
\renewcommand{\arraystretch}{0.95}
\begin{tabular}{@{}lccrrrrrr@{}}
\toprule
{[\%]} & & & \multicolumn{2}{c}{Query level$\uparrow$} & \multicolumn{3}{c}{Interval level$\uparrow$} & Window\\
\cmidrule(lr){4-5}\cmidrule(lr){6-8}\cmidrule(l){9-9}
Model / condition & \#Params. & Frames & GAcc@0.5 & GAcc@0.75 & mIoU & F1@0.5 & F1@0.75 & Viol.$\downarrow$\\
\midrule
Human (subset) & -- & 1 FPS & 89.00 & 85.00 & 89.40 & 93.23 & 89.57 & --\\
\midrule
\multicolumn{9}{@{}l}{\textit{Proprietary MLLMs}}\\
Claude Fable 5.2~\cite{anthropic2026fable52} & -- & 1 FPS & \textbf{48.19} & \textbf{29.75} & \textbf{49.86} & \textbf{55.70} & \textbf{34.60} & 13.55\\
Claude Opus 5.5~\cite{anthropic2026opus55} & -- & 1 FPS & 32.03 & 19.01 & 33.30 & 37.59 & 22.40 & 18.93\\
GPT-6 Astra~\cite{openai2026astra} & -- & 1 FPS & \underline{40.15} & \underline{28.56} & \underline{40.08} & \underline{44.69} & \underline{32.18} & \underline{11.13}\\
GPT-6.1 Sol~\cite{openai2026sol61} & -- & 1 FPS & 36.99 & 23.48 & 36.87 & 41.74 & 27.68 & \textbf{10.68}\\
\midrule
\multicolumn{9}{@{}l}{\textit{Open-source MLLMs}}\\
Qwen3.5~\cite{qwen35_blog} & 122B-A10B & 1 FPS & 12.40 & 4.87 & 14.76 & 14.81 & 5.36 & 69.74\\
Qwen3.5~\cite{qwen35_blog} & 9B & 1 FPS & 8.95 & 3.65 & 11.99 & 10.61 & 3.85 & 76.14\\
InternVL3.5~\cite{internvl35_paper} & 38B & 64 & 5.76 & 1.97 & 9.65 & 7.24 & 2.12 & 78.95\\
InternVL3.5~\cite{internvl35_paper} & 8B & 64 & 3.39 & 1.14 & 6.56 & 4.68 & 0.99 & 76.74\\
Gemma-4~\cite{gemma4_report} & 12B & 64 & 4.73 & 2.45 & 5.85 & 4.31 & 1.29 & 79.74\\
LLaVA-Video~\cite{llavavideo_paper} & 72B & 64 & 3.28 & 1.34 & 5.55 & 4.10 & 1.22 & 81.26\\
\midrule
\multicolumn{9}{@{}l}{\textit{Temporal-grounding models}}\\
TimeLens2-8B~\cite{timelens2_paper} & 8B & 1 FPS & 8.95 & 2.76 & 14.90 & 10.39 & 3.31 & 90.61\\
TimeLens-8B~\cite{timelens_paper} & 8B & 1 FPS & 7.72 & 2.39 & 13.46 & 9.09 & 2.84 & 91.69\\
CycleGRPO-OMTG-4B~\cite{cyclegrpo_paper} & 4B & 1 FPS & 7.92 & 2.39 & 12.52 & 9.72 & 2.90 & 88.73\\
Time-R1-7B~\cite{timer1_paper} & 7B & 512 & 0.54 & 0.09 & 2.33 & 0.77 & 0.16 & 98.15\\
VideoChat-R1.5-7B~\cite{videochatr15_paper} & 7B & 512 & 0.03 & 0.00 & 15.88 & 1.51 & 0.23 & 94.06\\
\bottomrule
\end{tabular}
\par\smallskip
\begin{minipage}{\textwidth}
\end{minipage}
\vspace{-8mm}
\end{table*}

\vspace{-1mm}
\paragraph{Phase 1: Meta-Harness Optimization.}
\label{sec:metaharness}
At round $k$, each harness generates candidate queries and their answer time spans, which are checked by a verifier. A solver then answers the verified queries. The harness code, verification decisions, solver answers, and raw traces are recorded in a growing history $\mathcal D_k$.
A coding-agent inspects this history and generates revised harnesses $\mathcal H_{k+1}=\operatorname{Propose}(\mathcal D_k)$, which are subsequently evaluated and logged.
Aggregate scores cannot trace a failed query back to the harness decision that caused it.
Following Meta-Harness~\cite{metaharness}, the agent therefore examines individual failures to identify the responsible decisions, such as candidate-selection rules that admit boundary-crossing distractors.
Revisions may not hard-code entity identifiers, timestamps, or answer values, because this would fix the seen queries without changing how new ones are generated.

\vspace{-4mm}
\paragraph{Phase 2: Final Dataset Generation.}
The refined harness $\mathcal H^{*}$ is then frozen. The generator creates queries through it, the verifier checks them as in Phase~1, and the verified queries form \bench. Solver outcomes never accept or reject individual queries, because such selection would raise difficulty merely by discarding answerable queries.
We used GPT-6.1 Sol for the generator, verifier and solver.
The generator, verifier, and solver operated in separate calls with independent contexts.

\vspace{-4mm}
\paragraph{Quality control.}
We further conducted manual quality checks to assess query and GT reliability, with the protocol and results provided in the supplementary material.

\vspace{-2mm}
\subsection{Dataset Statistics}
\label{sec:dataset-stats}
\vspace{-1mm}
Fig.~\ref{fig:dataset-stats} shows the statistics of \bench, which contains 3,509 queries over 457 videos totaling 69.0\,h. \textbf{(a) Query type.} As shown in Fig.~\ref{fig:dataset-stats}~(a), window-based selection forms the core at 62.5\%, complemented by state composition (16.9\%), referent events (11.1\%), and ordinal selection (9.5\%). These query types include empty-answer cases (2.4\%), which test whether a model returns an explicit empty set when no occurrence qualifies. \textbf{(b) Videos.} All videos are front-camera recordings from nuPlan~\cite{nuplan}, whose HD maps and object annotations also provide the map and the annotation-derived scene graph. The videos come from four cities on two continents, and Fig.~\ref{fig:dataset-stats}~(c) shows that 92 of them exceed 12\,min, up to 49.7\,min. \textbf{(c) Queries and answers.} As shown in Fig.~\ref{fig:dataset-stats}~(d), queries contain 66.3 words on average because they compose spatial references and event conditions. \textbf{(d) Compositionality.} Fig.~\ref{fig:dataset-stats}~(b) shows that a query requires 3 to 25 reasoning steps, with a median of 10, and Fig.~\ref{fig:dataset-stats}~(e) shows that 46\% of the queries are road-layout queries and 33\% are cross-location queries. Examples and further statistics are in the supplementary material.

\vspace{-2mm}
\subsection{Evaluation Metrics}
\label{sec:metrics-def}
\vspace{-2mm}
We used grounding accuracy (GAcc), F1, and mean temporal IoU (mIoU) as metrics~\cite{tall,didemo,qvhighlights}.
We matched predicted and GT intervals one-to-one with a tIoU threshold $\theta$.
GAcc@$\theta$ counts a query as correct only if every GT interval is matched and no predicted interval remains unmatched, or, when no interval qualifies, if the model returns an explicit empty set.
GAcc@0.5 is the primary metric.
F1@$\theta$ and mIoU measure interval-level retrieval and localization on positive queries.
Detailed definitions of the evaluation metrics and abstention handling are provided in the supplementary material.

\vspace{-3mm}
\section{Experiments}
\label{sec:experiments}
\label{sec:metrics}
\vspace{-2mm}
\subsection{Experimental Setup}
\label{sec:mllm-eval}
\vspace{-1mm}
We benchmark \bench\ across three families of models. Proprietary multimodal LLMs include GPT-6.1 Sol, GPT-6 Astra, Claude Fable 5.2, and Claude Opus 5.5~\cite{openai2026sol61,openai2026astra,anthropic2026fable52,anthropic2026opus55}. Open-source multimodal LLMs cover 8B to 122B parameters through Qwen3.5, InternVL3.5, Gemma-4, and LLaVA-Video~\cite{qwen35_blog,internvl35_paper,gemma4_report,llavavideo_paper}. Temporal-grounding models include TimeLens, TimeLens2, CycleGRPO-OMTG, Time-R1, and VideoChat-R1.5~\cite{timelens_paper,timelens2_paper,cyclegrpo_paper,timer1_paper,videochatr15_paper}. 
The default input consists of the English query, shared answer rules, the map, and the entire video sampled at 1\,FPS.
Results for additional models are in the supplementary material.
As listed in Table~\ref{tab:benchmark-results}, models whose context cannot hold every frame receive 64 or 512 uniformly sampled frames.
No scene graph, GT, or construction record is supplied, tools are disabled, and additional input ablation results are provided in the supplementary material.

\vspace{-2mm}
\subsection{Main Results}
\vspace{-1mm}

\paragraph{Quantitative results.}
Table~\ref{tab:benchmark-results} shows the quantitative results on \bench.
No evaluated model reliably recovered complete answer sets.
The strongest model, Claude Fable 5.2, achieved 48.19\% GAcc@0.5 and 55.70\% F1@0.5, followed by GPT-6 Astra at 40.15\% and 44.69\%.
Under the stricter GAcc@0.75, the two models dropped to 29.75\% and 28.56\%.
This limitation held across model families.
The best open-source model, Qwen3.5-122B-A10B, reached 12.40\% GAcc@0.5, and temporal-grounding models reached at most 8.95\%.
The difficulty was not specific to GPT-6.1 Sol, the model used in construction, as Claude Opus 5.5, which took no part in it, scored 32.03\% against 36.99\% for Sol.
Accuracy also fell as more intervals had to be returned, from 55.8\% on queries with one GT interval to 6.2\% on those with three or more for Fable.
In contrast, human annotators achieved 89.0\% GAcc@0.5 on a shared 200-query subset, versus 39.5\% for Fable and 31.5\% for Astra.
The queries are thus answerable for humans, and current models fall far short.
Details of the human evaluation protocol and results are in the supplementary material.

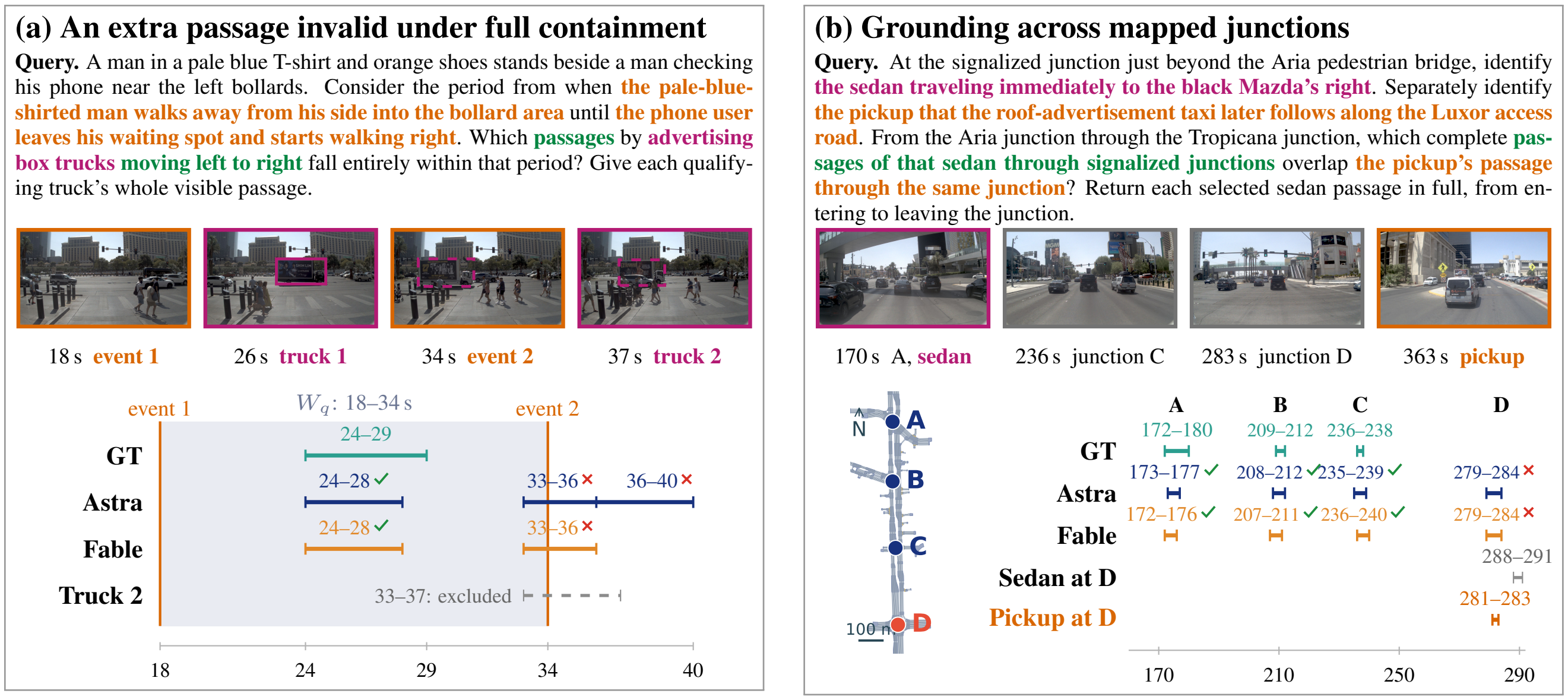
\begin{figure*}[t]
\centering
\definecolor{qualgt}{HTML}{2B9E8F}
\definecolor{qualastra}{HTML}{17317E}
\definecolor{qualfable}{HTML}{E18726}
\definecolor{qualwindow}{HTML}{8391B5}
\definecolor{exTgt}{rgb}{0.70,0.10,0.45}
\definecolor{exEvt}{rgb}{0.85,0.40,0.00}
\definecolor{exAct}{rgb}{0.00,0.52,0.25}
\providecommand{\exT}[1]{\textcolor{exTgt}{\textbf{#1}}}
\providecommand{\exE}[1]{\textcolor{exEvt}{\textbf{#1}}}
\providecommand{\exA}[1]{\textcolor{exAct}{\textbf{#1}}}
\definecolor{qualok}{HTML}{1E8E3E}
\definecolor{qualbad}{HTML}{D93025}
\newcommand{\qualframe}[5]{%
\begin{minipage}[t]{0.24\linewidth}\centering
\begin{tikzpicture}
\node[anchor=south west,inner sep=0] (img) {\includegraphics[width=\dimexpr\linewidth-2.4pt\relax]{figures/astra_cases/#1.jpg}};
\begin{scope}[x={(img.south east)},y={(img.north west)}]#5\end{scope}
\draw[#3,line width=1.2pt] (img.south west) rectangle (img.north east);
\end{tikzpicture}\\[-1pt]
{\scriptsize #2\,s\enspace #4}
\end{minipage}}
\newcommand{\qualok}[2]{\begin{scope}[shift={(#1,#2)},x=1mm,y=1mm]\draw[qualok,line width=.7pt] (-.7,.05)--(-.2,-.45)--(.75,.65);\end{scope}}
\newcommand{\qualbad}[2]{\begin{scope}[shift={(#1,#2)},x=1mm,y=1mm]\draw[qualbad,line width=.7pt] (-.5,-.5)--(.5,.5) (-.5,.5)--(.5,-.5);\end{scope}}
\newsavebox{\qualokbox}\sbox{\qualokbox}{\tikz[baseline=-.6ex]{\qualok{0}{0}}}
\newsavebox{\qualbadbox}\sbox{\qualbadbox}{\tikz[baseline=-.6ex]{\qualbad{0}{0}}}
\DeclareRobustCommand{\qualokglyph}{\usebox{\qualokbox}}
\DeclareRobustCommand{\qualbadglyph}{\usebox{\qualbadbox}}
\newcommand{\qualspan}[6]{%
\draw[#1,line width=1.3pt] (#2,#4)--(#3,#4);
\draw[#1,line width=.7pt] (#2,{#4-.065})--(#2,{#4+.065});
\draw[#1,line width=.7pt] (#3,{#4-.065})--(#3,{#4+.065});
\node[text=#1,font=\fontsize{6.5}{7}\selectfont,anchor=south] at ({(#2+#3)/2},{#4+.035}) {#5};
\node[anchor=east,font=\footnotesize\bfseries,text=black] at (-.25,#4) {#6};}
\newsavebox{\qualquerya}
\newsavebox{\qualqueryb}
\sbox{\qualquerya}{\begin{minipage}{\dimexpr.485\textwidth-7pt\relax}{\scriptsize\textbf{Query.} A man in a pale blue T-shirt and orange shoes stands beside a man checking his phone near the left bollards. Consider the period from when \exE{the pale-blue-shirted man walks away from his side into the bollard area} until \exE{the phone user leaves his waiting spot and starts walking right}. Which \exA{passages} by \exT{advertising box trucks} \exA{moving left to right} fall entirely within that period? Give each qualifying truck’s whole visible passage.\par}\end{minipage}}
\sbox{\qualqueryb}{\begin{minipage}{\dimexpr.485\textwidth-7pt\relax}{\scriptsize\textbf{Query.} At the signalized junction just beyond the Aria pedestrian bridge, identify \exT{the sedan traveling immediately to the black Mazda’s right}. Separately identify \exE{the pickup that the roof-advertisement taxi later follows along the Luxor access road}. From the Aria junction through the Tropicana junction, which complete \exA{passages of that sedan through signalized junctions} overlap \exE{the pickup’s passage through the same junction}? Return each selected sedan passage in full, from entering to leaving the junction.\par}\end{minipage}}
\newlength{\qualqueryheight}
\setlength{\qualqueryheight}{\dimexpr\ht\qualquerya+\dp\qualquerya\relax}
\ifdim\dimexpr\ht\qualqueryb+\dp\qualqueryb\relax>\qualqueryheight
\setlength{\qualqueryheight}{\dimexpr\ht\qualqueryb+\dp\qualqueryb\relax}
\fi
\newcommand{\qualpanel}[1]{{\setlength{\fboxsep}{3pt}\setlength{\fboxrule}{.5pt}\fcolorbox{black!40}{white}{\begin{minipage}[t]{\dimexpr.485\textwidth-7pt\relax}#1\end{minipage}}}}
\newcommand{\qualnote}[1]{\fontsize{6.5}{7}\selectfont #1}
\qualpanel{%
\textbf{(a) An extra passage invalid under full containment}\par\vspace{2pt}
\begin{minipage}[t][\qualqueryheight][t]{\linewidth}\usebox{\qualquerya}\end{minipage}
\vspace{3pt}
\qualframe{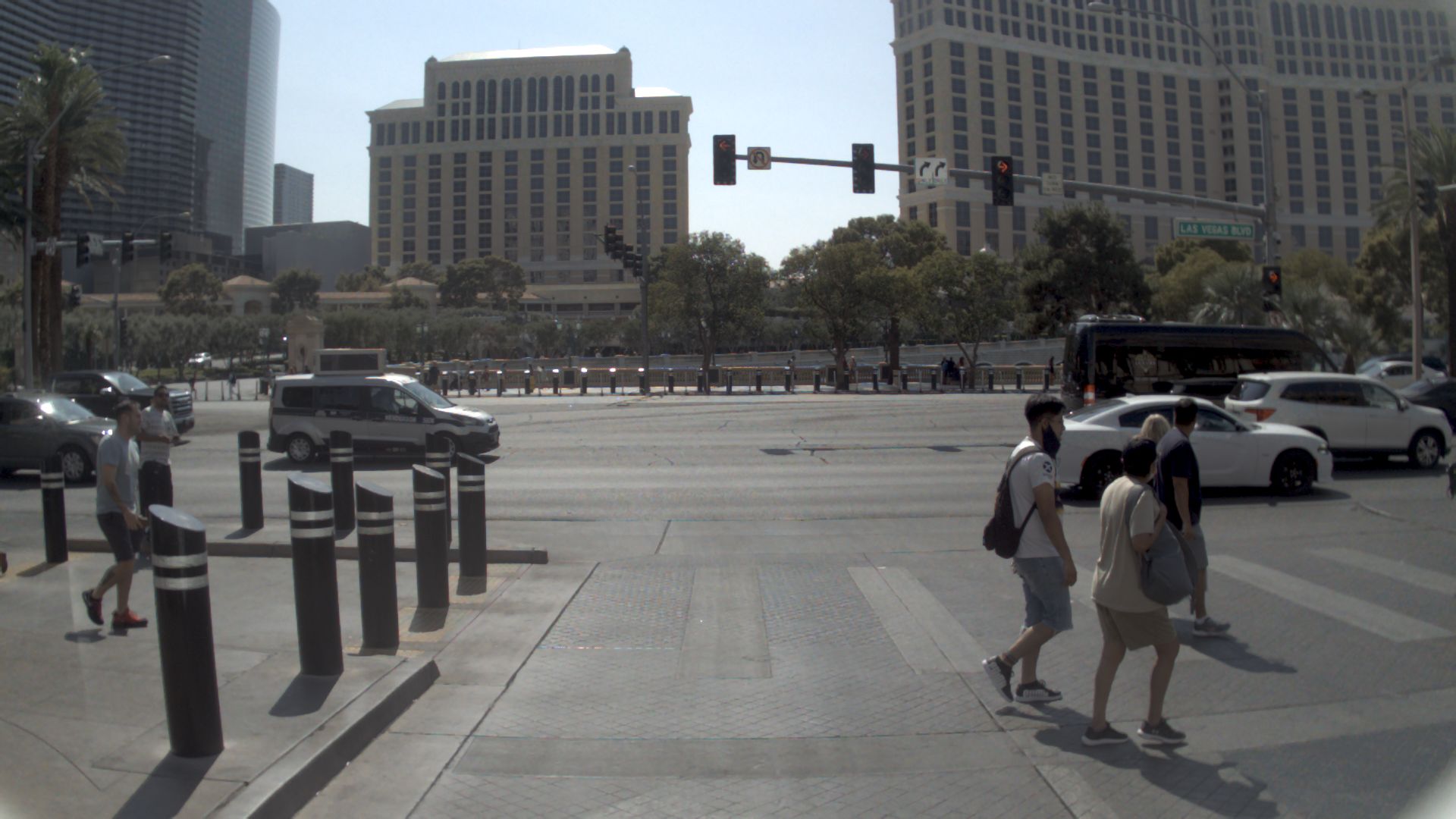}{18}{exEvt}{\exE{event 1}}{}\hfill
\qualframe{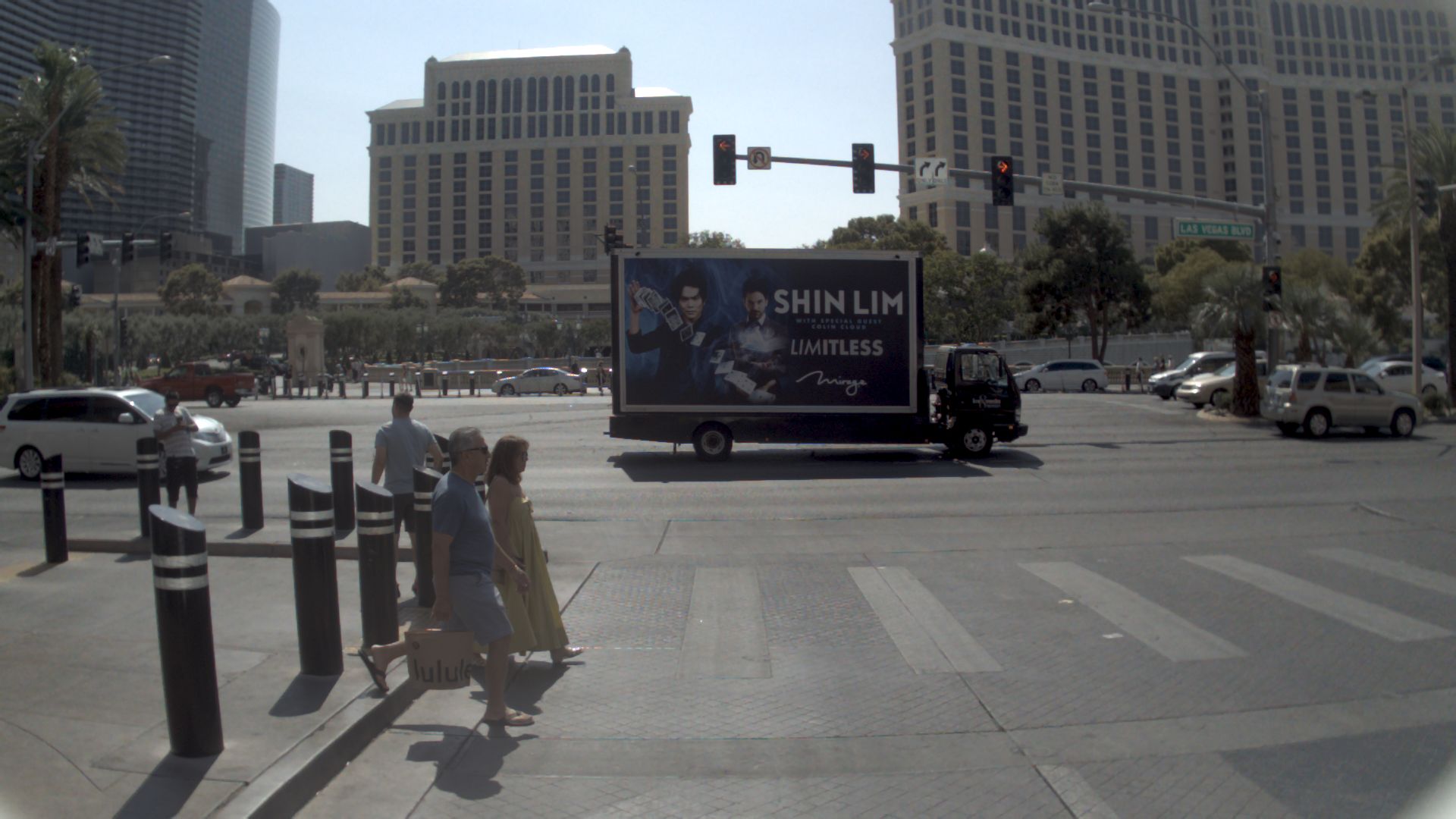}{26}{exTgt}{\exT{truck 1}}{\draw[exTgt,line width=.9pt] (.416,.44) rectangle (.705,.70);}\hfill
\qualframe{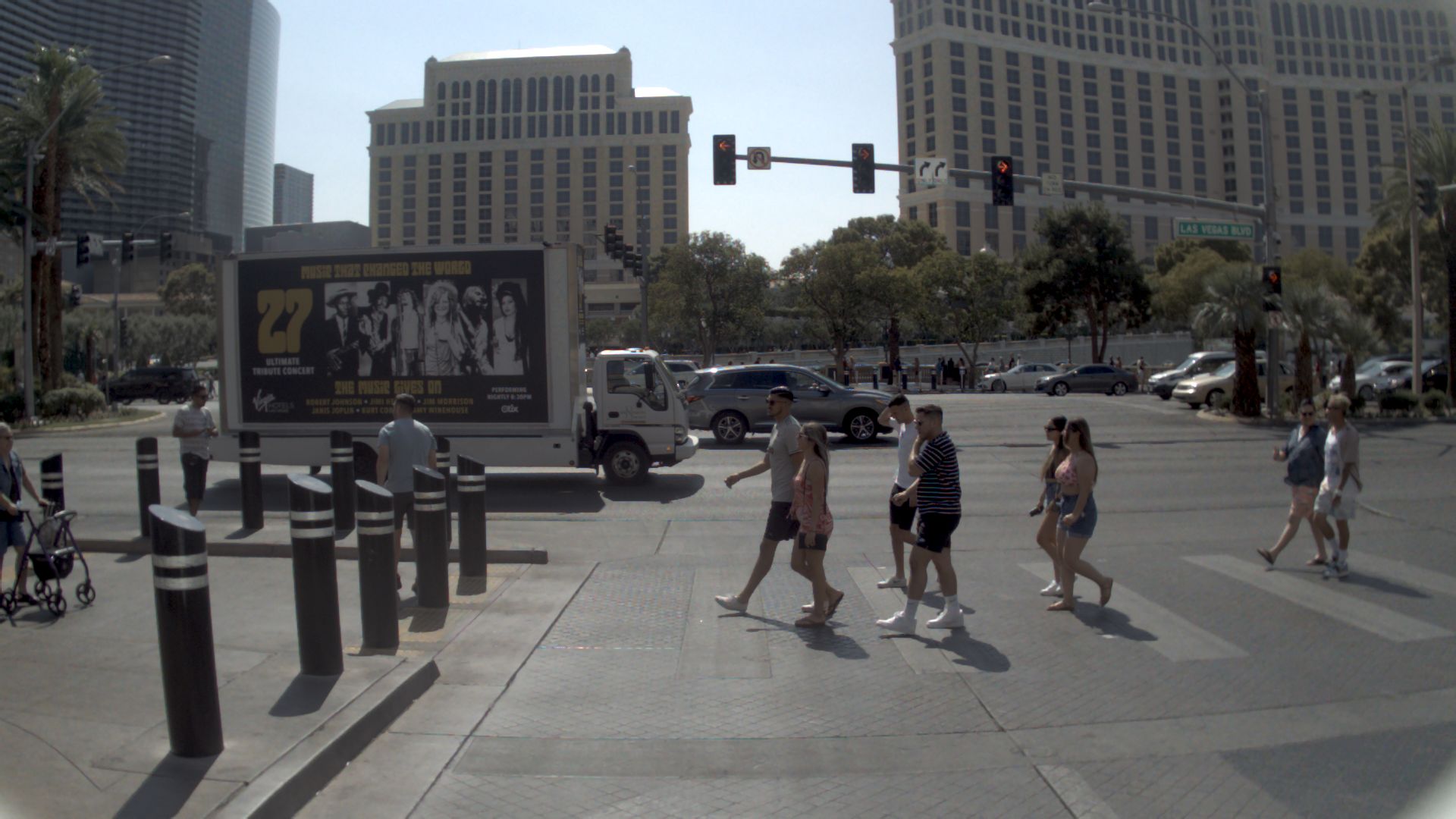}{34}{exEvt}{\exE{event 2}}{\draw[exTgt,line width=.9pt,dashed] (.152,.415) rectangle (.477,.70);}\hfill
\qualframe{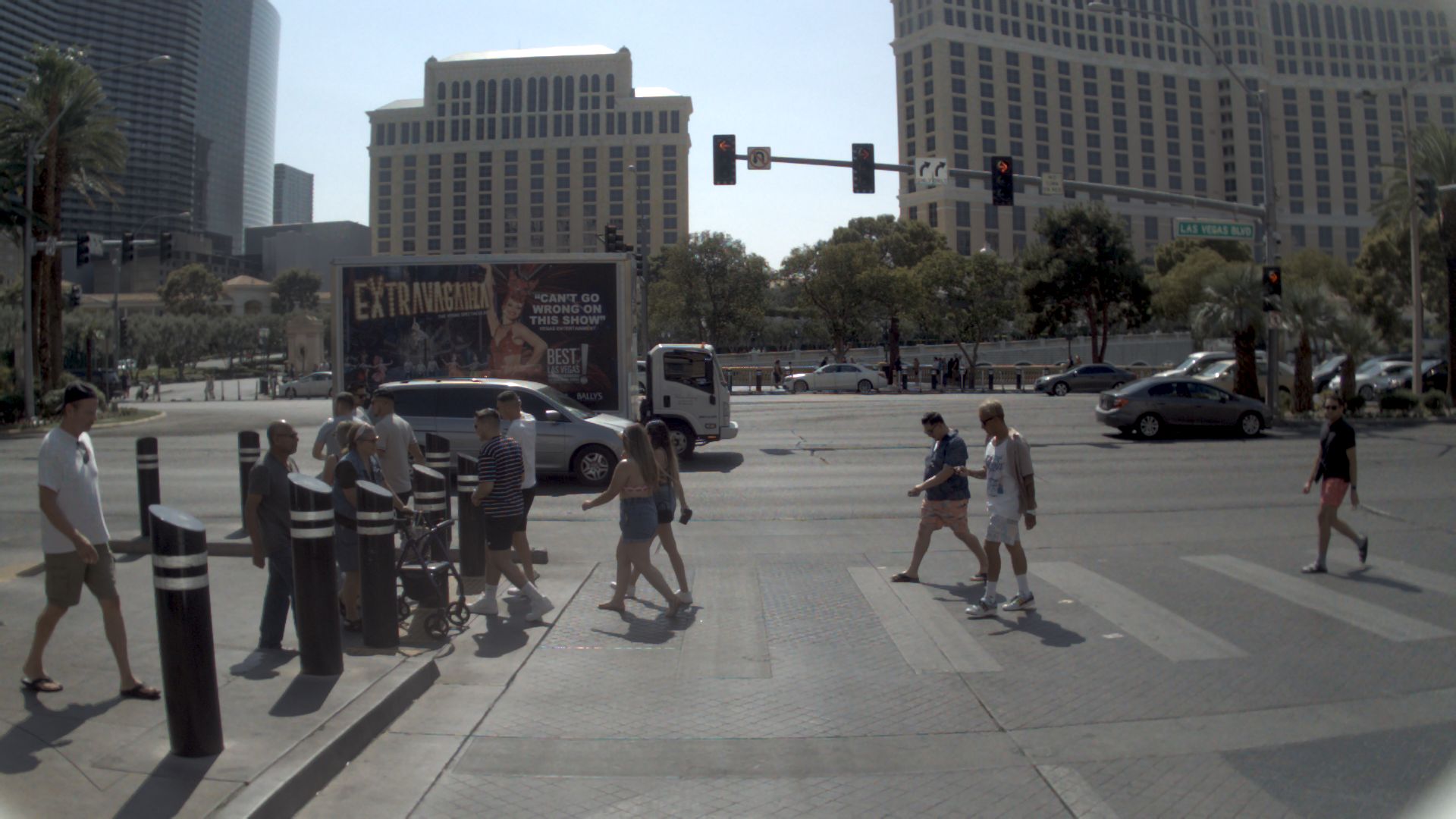}{37}{exTgt}{\exT{truck 2}}{\draw[exTgt,line width=.9pt,dashed] (.233,.425) rectangle (.50,.69);}
\par\vspace{3pt}\centering
\begin{tikzpicture}[x=.27cm,y=1cm]
\path[use as bounding box] (-5,-2.6) rectangle (23.5,.68);
\fill[qualwindow!18] (0,.28) rectangle (16,-2.0);
\draw[exEvt,line width=.8pt] (0,.28)--(0,-2.0) (16,.28)--(16,-2.0);
\node[font=\scriptsize,text=exEvt,anchor=south,inner sep=1pt] at (0,.3) {event 1};
\node[font=\scriptsize,text=exEvt,anchor=south,inner sep=1pt] at (16,.3) {event 2};
\node[font=\scriptsize,text=qualwindow!80!black,anchor=south,inner sep=1pt] at (8,.3) {$W_q$: 18--34\,s};
\qualspan{qualgt}{6}{11}{-.1}{24--29}{GT}
\qualspan{qualastra}{6}{10}{-.62}{24--28\,\qualokglyph}{Astra}
\draw[qualastra,line width=1.3pt] (15,-.62)--(18,-.62) (18,-.62)--(22,-.62);
\draw[qualastra,line width=.7pt] (15,-.685)--(15,-.555) (18,-.685)--(18,-.555) (22,-.685)--(22,-.555);
\node[font=\fontsize{6.5}{7}\selectfont,text=qualastra,anchor=south] at (16.5,-.585) {33--36\,\qualbadglyph};
\node[font=\fontsize{6.5}{7}\selectfont,text=qualastra,anchor=south] at (20.6,-.585) {36--40\,\qualbadglyph};
\qualspan{qualfable}{6}{10}{-1.14}{24--28\,\qualokglyph}{Fable}
\draw[qualfable,line width=1.3pt] (15,-1.14)--(18,-1.14);
\draw[qualfable,line width=.7pt] (15,-1.205)--(15,-1.075) (18,-1.205)--(18,-1.075);
\node[font=\fontsize{6.5}{7}\selectfont,text=qualfable,anchor=south] at (16.5,-1.105) {33--36\,\qualbadglyph};
\draw[black!45,dashed,line width=1pt] (15,-1.66)--(19,-1.66);
\draw[black!45] (15,-1.725)--(15,-1.595) (19,-1.725)--(19,-1.595);
\node[anchor=east,font=\footnotesize\bfseries,text=black] at (-.25,-1.66) {Truck 2};
\node[text=black!60,anchor=east,inner sep=2pt] at (14.8,-1.66) {\qualnote{33--37: excluded}};
\draw[gray!60] (0,-2.22)--(22,-2.22);
\foreach \x/\t in {0/18,6/24,11/29,16/34,22/40}{
\draw[gray!60] (\x,-2.18)--(\x,-2.27);
\node[font=\fontsize{6.5}{7}\selectfont,anchor=north] at (\x,-2.29) {\t};}
\end{tikzpicture}}\hfill
\qualpanel{%
\textbf{(b) Grounding across mapped junctions}\par\vspace{2pt}
\begin{minipage}[t][\qualqueryheight][t]{\linewidth}\usebox{\qualqueryb}\end{minipage}
\vspace{3pt}
\qualframe{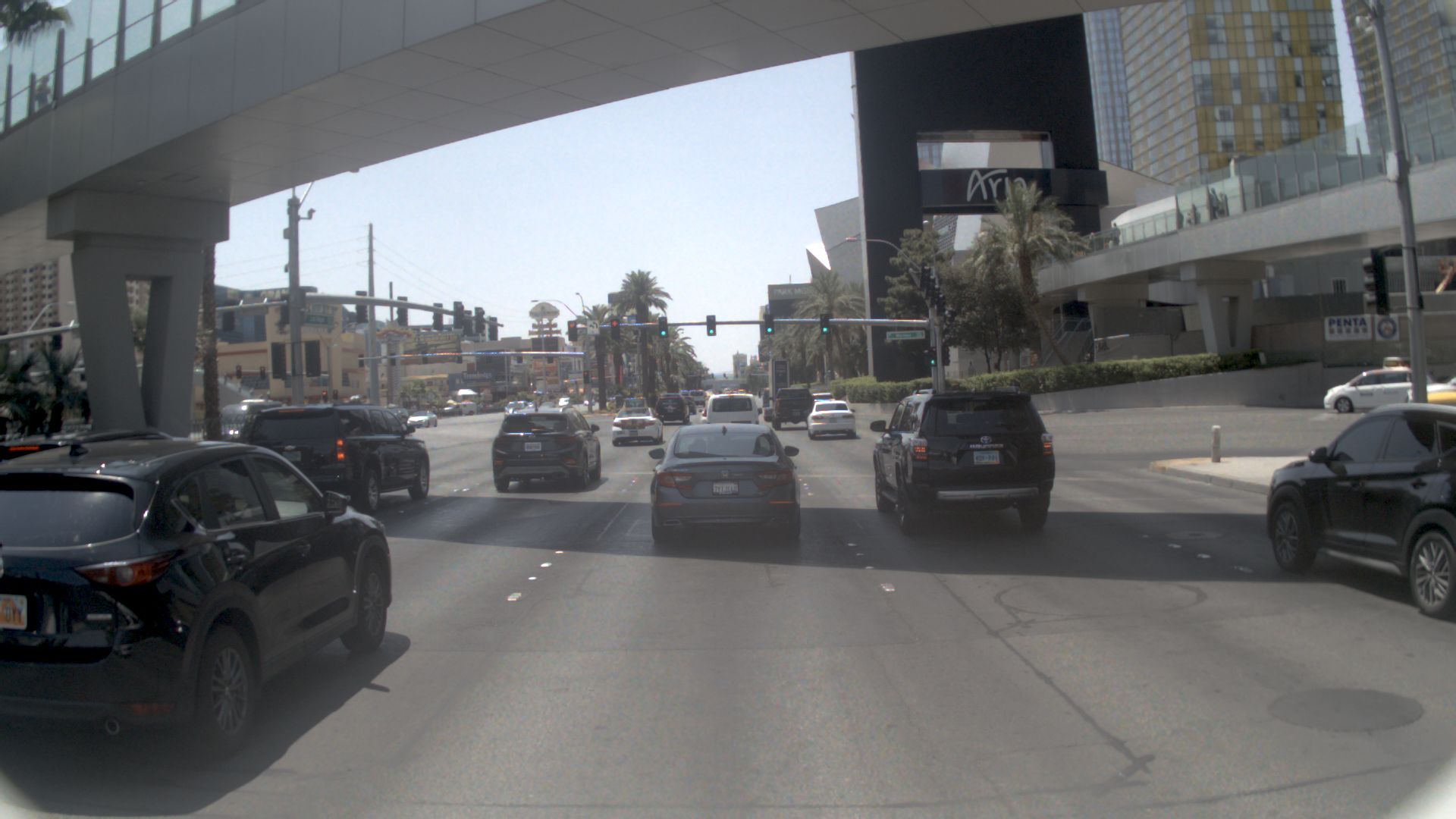}{170}{exTgt}{A, \exT{sedan}}{}\hfill
\qualframe{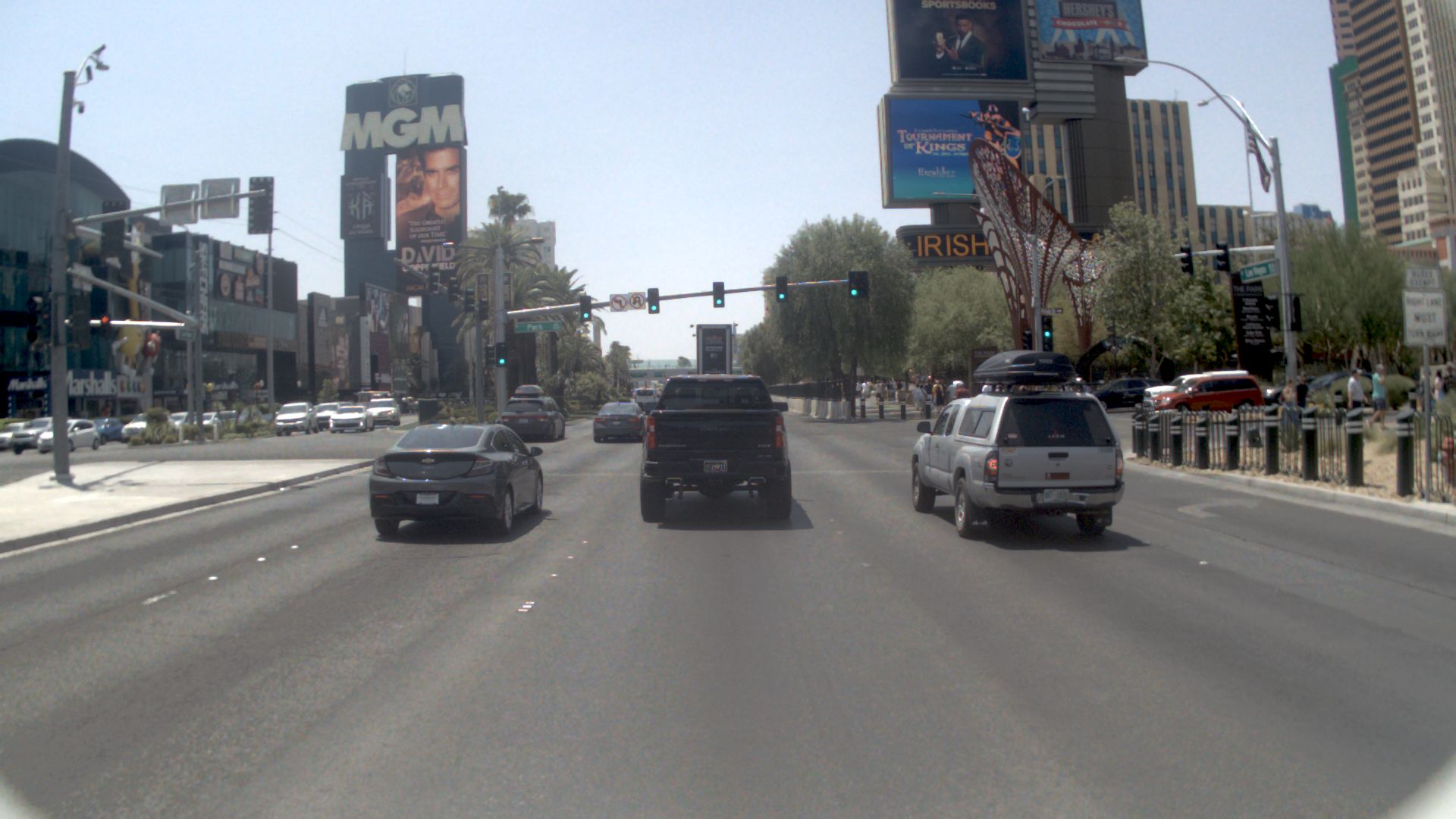}{236}{black!55}{junction C}{}\hfill
\qualframe{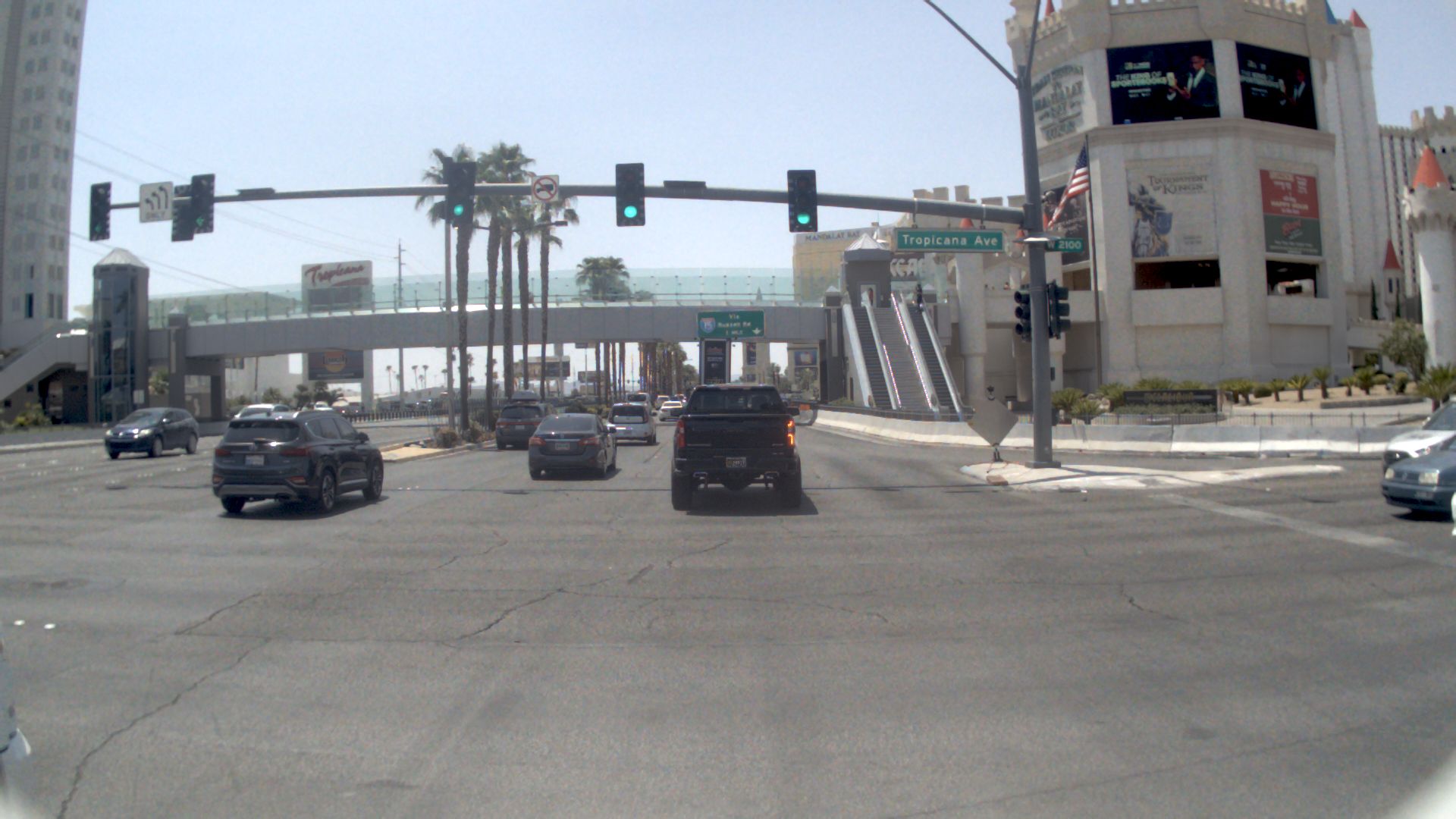}{283}{black!55}{junction D}{}\hfill
\qualframe{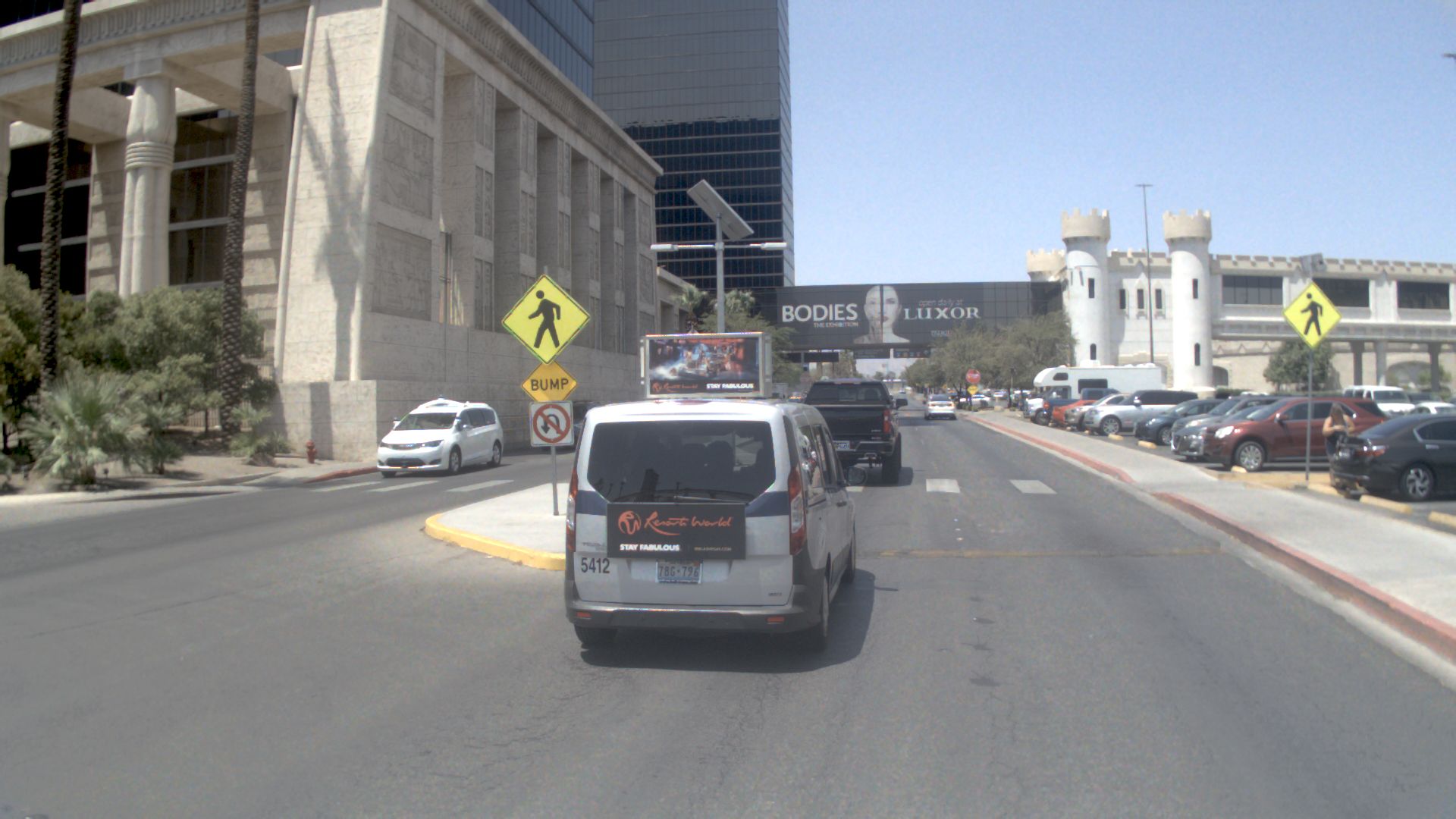}{363}{exEvt}{\exE{pickup}}{}
\par\vspace{3pt}
\begin{minipage}[t]{.21\linewidth}\vspace{0pt}\centering
\includegraphics[height=2.95cm,width=\linewidth,keepaspectratio]{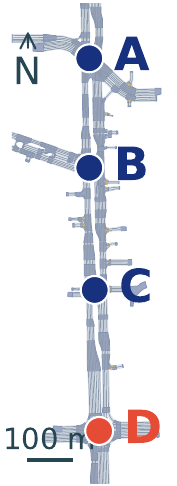}
\end{minipage}\hfill
\begin{minipage}[t]{.77\linewidth}\vspace{0pt}\centering
\begin{tikzpicture}[x=.0335cm,y=1cm]
\path[use as bounding box] (-42,-2.6) rectangle (135,.68);
\foreach \x/\l in {16/A,50.5/B,77/C,124/D}{\node[font=\scriptsize\bfseries,text=black] at (\x,.52) {\l};}
\qualspan{qualgt}{12}{20}{0}{172--180}{GT}
\foreach \a/\b/\lab in {49/52/{209--212},76/78/{236--238}}{
\draw[qualgt,line width=1.3pt] (\a,0)--(\b,0);
\draw[qualgt,line width=.7pt] (\a,-.065)--(\a,.065) (\b,-.065)--(\b,.065);
\node[text=qualgt,font=\fontsize{6}{7}\selectfont,anchor=south] at ({(\a+\b)/2},.035) {\lab};}
\qualspan{qualastra}{13}{17}{-.47}{173--177\,\qualokglyph}{Astra}
\foreach \a/\b/\lab in {48/52/{208--212\,\qualokglyph},75/79/{235--239\,\qualokglyph},119/124/{279--284\,\qualbadglyph}}{
\draw[qualastra,line width=1.3pt] (\a,-.47)--(\b,-.47);
\draw[qualastra,line width=.7pt] (\a,-.535)--(\a,-.405) (\b,-.535)--(\b,-.405);
\node[text=qualastra,font=\fontsize{6}{7}\selectfont,anchor=south] at ({(\a+\b)/2},-.435) {\lab};}
\qualspan{qualfable}{12}{16}{-.94}{172--176\,\qualokglyph}{Fable}
\foreach \a/\b/\lab in {47/51/{207--211\,\qualokglyph},76/80/{236--240\,\qualokglyph},119/124/{279--284\,\qualbadglyph}}{
\draw[qualfable,line width=1.3pt] (\a,-.94)--(\b,-.94);
\draw[qualfable,line width=.7pt] (\a,-1.005)--(\a,-.875) (\b,-1.005)--(\b,-.875);
\node[text=qualfable,font=\fontsize{6}{7}\selectfont,anchor=south] at ({(\a+\b)/2},-.905) {\lab};}
\draw[black!45,dashed,line width=1pt] (128,-1.41)--(131,-1.41);
\draw[black!45] (128,-1.475)--(128,-1.345) (131,-1.475)--(131,-1.345);
\node[text=black!60,font=\fontsize{6.5}{7}\selectfont,anchor=south] at (129.5,-1.375) {288--291};
\node[anchor=east,font=\footnotesize\bfseries,text=black] at (-.25,-1.41) {Sedan at D};
\qualspan{exEvt}{121}{123}{-1.88}{281--283}{\textcolor{exEvt}{Pickup at D}}
\draw[gray!60] (0,-2.22)--(132,-2.22);
\foreach \x/\t in {10/170,50/210,90/250,130/290}{
\draw[gray!60] (\x,-2.18)--(\x,-2.27);
\node[font=\fontsize{6.5}{7}\selectfont,anchor=north] at (\x,-2.29) {\t};}
\end{tikzpicture}
\end{minipage}}
\vspace{-3mm}
\caption{\textbf{Qualitative failure cases of GPT-6 Astra and Claude Fable 5.2 on \bench.} (a) A full-containment query. (b) A query that spans several locations. As in Fig.~\ref{fig:benchmark-examples}, colors indicate the \exT{target}, the \exE{events}, and the \exA{activity}. Teal, navy, and orange lines indicate the GT, Astra, and Fable intervals, respectively, and gray dashed lines indicate occurrences that do not qualify. \qualokglyph{} and \qualbadglyph{} indicate predicted intervals that do and do not match a GT interval at tIoU 0.5. Time is in seconds, and the letters on the map are added for illustration.}
\label{fig:qualitative-failures}
\vspace{-6mm}
\end{figure*}

\vspace{-4mm}
\paragraph{Qualitative failure cases.}
Fig.~\ref{fig:qualitative-failures} shows two failure cases of Astra and Fable.
In Fig.~\ref{fig:qualitative-failures}~(a), only the advertising-truck passage at 24–29 s lies entirely within the event-defined window (18–34 s), but both models also returned 33–36 s, corresponding to a passage that crosses the window boundary. In Fig.~\ref{fig:qualitative-failures}~(b), both models recovered the three qualifying sedan passages across mapped junctions but additionally returned 279–284 s at junction D, where the sedan and pickup passed at non-overlapping times (288–291 s and 281–283 s). These cases illustrate over-retrieval under temporal constraints, including those requiring cross-location grounding.

\vspace{-2mm}
\subsection{Analysis}
\label{sec:analysis}
\vspace{-1mm}
\begin{figure}[t]
\centering
\includegraphics[width=\columnwidth]{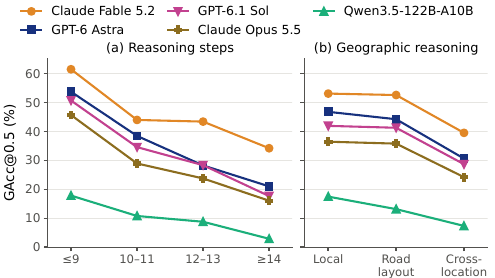}
\vspace{-8mm}
\caption{\textbf{GAcc@0.5 by (a) number of reasoning steps and (b) geographic reasoning.} Both panels are reweighted to the overall mix of query types and video durations. In (b), local, road-layout, and cross-location queries refer to one view or landmark, the road network at one location, and several locations, respectively.}
\label{fig:length-results}
\vspace{-6mm}
\end{figure}

\paragraph{Compositional complexity.}
Fig.~\ref{fig:length-results}(a) shows GAcc@0.5 by the number of reasoning steps.
GAcc@0.5 decreased monotonically with the number of steps for all five models.
The queries were assigned 3–25 reasoning steps, with a median of 10.
Fable achieved 61.5\% on queries with at most 9 steps and 34.2\% on those with 14 or more.
Astra decreased from 53.7\% to 21.0\%.
The decline persisted after reweighting each group to match the overall distributions of query types and video durations.
These results suggest that lower accuracy is associated with greater reasoning complexity beyond differences in query type and video duration.
\begin{figure}[t]
\centering
\includegraphics[width=0.9\columnwidth]{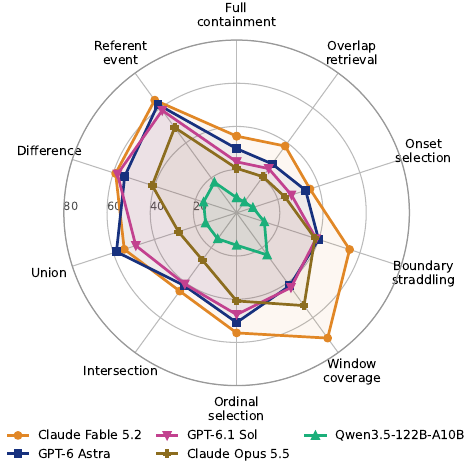}
\vspace{-3mm}
\caption{\textbf{Grounding accuracy by query type.} GAcc@0.5 [\%] of five models across the ten query types defined in Sec.~\ref{sec:task-def}.}
\label{fig:category-radar}
\vspace{-6mm}
\end{figure}

\vspace{-10mm}
\paragraph{Boundary reasoning.}
Fig.~\ref{fig:category-radar} shows GAcc@0.5 by query type for five models.
Models located a referred target's activity far more often than they selected the occurrences that satisfy a window relation.
Fable achieved 64.5\% on referent events, which apply no temporal operator, but 35.5\%, 38.2\%, and 35.7\% on full containment, overlap retrieval, and onset selection, the three lowest types for all four proprietary models.
The relation to the window mattered more than the window itself, since Fable achieved 71.7\% on window coverage, which also uses an event-defined window.
Accuracy remained low on overlap retrieval, even though boundary-crossing occurrences were permitted.
The difficulty is therefore not limited to the strict containment rule.
For full-containment queries, the lowest share of predicted intervals outside the event window was 10.68\% among proprietary models, compared with 69.74\% among open-source models and 88.73\% among temporal-grounding models.
Fig.~\ref{fig:qualitative-failures}(a) shows such a violation by the two strongest models on a full-containment query.
Results for all models are provided in the supplementary material.

\begin{table}[t]
\centering\footnotesize
\caption{\textbf{Grounding performance by geographic type and selection category.} GAcc@0.5 [\%] is reported for each combination. Local, Road, and Cross denote local, road-layout, and cross-location queries, respectively.}
\label{tab:geo-selection}
\vspace{-3mm}
\setlength{\tabcolsep}{4pt}
\begin{tabular}{@{}lrrrrrr@{}}
\toprule
 & \multicolumn{3}{c}{Claude Fable 5.2} & \multicolumn{3}{c}{GPT-6 Astra}\\
\cmidrule(lr){2-4}\cmidrule(l){5-7}
Selection category & Local & Road & Cross & Local & Road & Cross\\
\midrule
Window-based selection & 49.2 & 50.0 & 33.1 & 38.6 & 37.2 & 24.6\\
Ordinal selection & 55.6 & 66.7 & 43.0 & 57.8 & 59.5 & 38.5\\
State composition & 55.5 & 51.1 & 36.7 & 58.8 & 49.5 & 26.0\\
Referent event & 56.2 & 66.7 & 67.4 & 58.4 & 67.9 & 57.4\\
\bottomrule
\end{tabular}
\vspace{-6mm}
\end{table}

\vspace{-5mm}
\paragraph{Geo-temporal dependency.}
Fig.~\ref{fig:length-results}(b) shows GAcc@0.5 by geographic type.
Accuracy dropped on queries that relate observations across locations.
We grouped the queries into the three geographic types defined in Sec.~\ref{sec:task-def}, which comprise 714 local, 1,629 road-layout, and 1,166 cross-location queries.
After the same reweighting, Fable achieved 53.1\% on local queries and 52.6\% on road-layout queries but 39.5\% on cross-location queries.
All four proprietary models scored at least 11.6 points lower on cross-location queries than on road-layout queries.
Cross-location queries remained the hardest for all five models after also reweighting by the number of steps, with Fable at 42.3\% versus 51.8\% on road-layout queries.
Accuracy was thus lower only when a query required integrating evidence from separated locations, not when it merely referred to a landmark or the road layout.
This integration is a central requirement of compositional geo-temporal grounding.
Table~\ref{tab:geo-selection} shows GAcc@0.5 by geographic type and selection category, without reweighting.
The cross-location penalty depended on the selection operation.
On referent events, Fable achieved 66.7\% on road-layout queries and 67.4\% on cross-location queries, whereas on window-based selection it fell from 50.0\% to 33.1\%.
For all five models, the drop from road-layout to cross-location queries was smaller on referent events than on window-based selection, ordinal selection, or state composition.
Relating observations across locations was thus hardest when a temporal selection depended on their relation, as illustrated in Fig.~\ref{fig:qualitative-failures}(b).

\vspace{-3mm}
\section{Ablation Study of FiRM}
\label{sec:harness-eval}

\begin{table}[t]
\centering\footnotesize
\caption{\textbf{Quantitative results of the FiRM ablation.} Each variant generates 100 queries, and Invalid denotes those that fail human verification. GPT-6 Astra is evaluated on the valid queries. Steps and Cross-loc.\ denote the mean number of reasoning steps and the share of cross-location queries.}
\label{tab:generation-ablation}
\vspace{-3mm}
\setlength{\tabcolsep}{2pt}
\begin{tabular}{@{}lrrrrr@{}}
\toprule
Variant & Invalid$\downarrow$ & GAcc@0.5$\downarrow$ & mIoU$\downarrow$ & Steps$\uparrow$ & Cross-loc.$\uparrow$\\
 & & {[\%]} & {[\%]} & & {[\%]}\\
\midrule
Full (FiRM) & \textbf{7} & \textbf{43.0} & \textbf{43.1} & \textbf{10.6} & \textbf{35.5}\\
w/o Meta-Harness & 15 & 64.7 & 69.2 & 7.8 & 29.4\\
w/o 4D Scene Graph & 25 & 86.7 & 81.0 & 7.4 & 13.3\\
w/o Map & 10 & 61.1 & 57.3 & 9.0 & 4.4\\
\bottomrule
\end{tabular}
\vspace{-6mm}
\end{table}

\vspace{-2mm}
\paragraph{Experimental setup.}
We evaluated the effects of meta-harness refinement and structured spatial context on query validity and difficulty.
We selected 20 videos from the same data source used to construct ALiBi-Bench, with no overlap with the videos used for \proposed.
We compared full FiRM with three variants.
The w/o Meta-Harness variant used the initial harness before Phase~1 refinement, whereas the w/o 4D Scene Graph and w/o Map variants kept the refined harness and removed only the corresponding generation input.
Each variant generated five queries per video, yielding 100 queries.
After generation, we manually verified every query and evaluated GPT-6 Astra, which took no part in generation or refinement, only on the valid ones using GAcc@0.5 and mIoU.

\vspace{-5mm}
\paragraph{Results.}
Table~\ref{tab:generation-ablation} shows the quantitative results of the FiRM ablation.
Full FiRM generated the fewest invalid queries and the hardest queries, at 43.0\% GAcc@0.5 and 43.1\% mIoU.
Removing meta-harness refinement, the 4D scene graph, and the map increased invalid queries to 15, 25, and 10 and GAcc@0.5 to 64.7\%, 86.7\%, and 61.1\%, respectively, and mIoU followed the same trend.
Full FiRM also yielded the most reasoning steps, 10.6 versus 7.8, 7.4, and 9.0.
Removing meta-harness refinement mainly reduced steps, whereas removing the map kept 9.0 steps but cut cross-location queries from 35.5\% to 4.4\%.
Each component thus plays a complementary role in generating valid, challenging, and compositional queries.

\vspace{-4mm}
\section{Conclusion}
\vspace{-2mm}
We introduced \bench, a benchmark for compositional geo-temporal grounding with 3,509 queries over 457 city-scale videos.
We constructed it with FiRM, which grounds queries in a 4D scene graph and a map and refines reusable query-generation procedures through evidence checks and solver failures.
Ablations showed that FiRM generated harder queries with fewer invalid cases than variants without harness refinement, the 4D scene graph, or the map.
The two strongest MLLMs, Claude Fable 5.2 and GPT-6 Astra, returned complete answers for only 48.2\% and 40.2\% of queries, whereas human annotators reached 89.0\%.
Accuracy decreased as queries composed reasoning steps, selected occurrences by an event-defined window, and related observations across locations.
\bench~reveals substantial limitations in current MLLMs' ability to exhaustively retrieve activity intervals under compositional geographic and temporal constraints.
Future work will explore methods that reason over geographic references and event-defined temporal constraints to improve exhaustive retrieval of activity intervals.

\iftoggle{cvprfinal}{%
\section*{Acknowledgments}
This work was partially supported by JSPS KAKENHI Grant Number 25K03177, JST PRESTO Grant Number JPMJPR22P8, JST Moonshot, and JST BOOST, Japan Grant Number JPMJBS2409.
}{}

\iftoggle{cvprfinal}{}{\input{sec/08_llm_usage}}

{
    \small
    \bibliographystyle{ieeenat_fullname}
    \bibliography{references}
}

\ifwithsupp
\clearpage
\maketitlesupplementary
\appendix
\setcounter{table}{0}
\setcounter{figure}{0}
\setcounter{equation}{0}
\renewcommand{\thetable}{S\arabic{table}}
\renewcommand{\thefigure}{S\arabic{figure}}
\renewcommand{\theequation}{S\arabic{equation}}
\providecommand{\prov}[1]{\textcolor{blue}{#1}}
\setlength{\textfloatsep}{10pt plus 2pt minus 2pt}
\setlength{\dbltextfloatsep}{10pt plus 2pt minus 2pt}
\setlength{\floatsep}{8pt plus 2pt minus 2pt}
\setlength{\dblfloatsep}{8pt plus 2pt minus 2pt}
\setlength{\intextsep}{8pt plus 2pt minus 2pt}
\definecolor{exTgt}{rgb}{0.70,0.10,0.45}
\definecolor{exEvt}{rgb}{0.85,0.40,0.00}
\definecolor{exAct}{rgb}{0.00,0.52,0.25}
\providecommand{\exT}[1]{\textcolor{exTgt}{\textbf{#1}}}
\providecommand{\exE}[1]{\textcolor{exEvt}{\textbf{#1}}}
\providecommand{\exA}[1]{\textcolor{exAct}{\textbf{#1}}}

\section{Query Type Details}
\label{sec:supp-task-notes}
The selection operation of each query defines ten query types in four categories.
Each query is labeled by the selection operation that determines its answer set. Ordinal words or events that only identify the target or the window do not change its type.
Table~\ref{tab:query-taxonomy} lists their selection rules and query counts, and Table~\ref{tab:query-examples} gives a complete example query of each type.

\vspace{-4mm}
\paragraph{Window-based selection.}
These five types compare each occurrence with a window defined by boundary events, either between two events or over the course of one event, such as while a signal is yellow, and return each selected occurrence in full, even when part of it lies outside the window.
Fig.~2~(a) of the main paper shows how they select different occurrences for the same window.
\begin{itemize}
\item \textit{Full containment} keeps an occurrence only when it starts and ends inside the window. An occurrence that crosses either boundary is excluded.
\item \textit{Overlap retrieval} keeps every occurrence that is in progress at some time within the window, including those that start before it or end after it.
\item \textit{Onset selection} keeps the occurrences that start within the window, regardless of when they end. A state change, such as a signal turning green, counts as an onset.
\item \textit{Boundary straddling} keeps the occurrences that cross one of the window boundaries, beginning before it and ending after it. When a query names a single boundary event, that event is the boundary.
\item \textit{Window coverage} keeps the occurrences that are in progress throughout the window, starting no later than its start and ending no earlier than its end.
\end{itemize}

\begin{table}[t]
\centering\footnotesize
\caption{\textbf{Query types and their selection rules.} $[s,e]$ denotes an occurrence of the queried activity, and $W_q=[w_s,w_e]$ denotes the event-defined window. $A$ and $B$ denote two stated conditions, such as door or signal states. \# is the number of queries.}
\label{tab:query-taxonomy}
\vspace{-3mm}
\setlength{\tabcolsep}{4pt}
\renewcommand{\arraystretch}{1.1}
\begin{tabular}{@{}llr@{}}
\toprule
Type & Selection rule & \#\\
\midrule
\multicolumn{3}{@{}l}{\textit{Window-based selection}}\\
Full containment & $w_s \le s \ \wedge\ e \le w_e$ & 626\\
Overlap retrieval & $s \le w_e \ \wedge\ e \ge w_s$ & 518\\
Onset selection & $w_s \le s \le w_e$ & 420\\
Boundary straddling & $s < w_s < e \ \vee\ s < w_e < e$ & 318\\
Window coverage & $s \le w_s \ \wedge\ w_e \le e$ & 311\\
\midrule
\multicolumn{3}{@{}l}{\textit{Ordinal selection}}\\
Ordinal selection & $k$-th of the qualifying occurrences & 333\\
\midrule
\multicolumn{3}{@{}l}{\textit{State composition}}\\
Intersection & $A \wedge B$ & 429\\
Union & $A \vee B$ & 53\\
Difference & $A \wedge \neg B$ & 112\\
\midrule
\multicolumn{3}{@{}l}{\textit{Referent event}}\\
Referent event & all occurrences, no temporal operator & 389\\
\bottomrule
\end{tabular}
\vspace{-2mm}
\end{table}

\begin{table*}[t]
\centering\scriptsize
\caption{\textbf{Example queries for each query type.} Colors mark the \exT{target}, the \exE{events}, and the \exA{activity} or stated conditions, as in Fig.~2 of the main paper. The query types follow Fig.~4~(a) of the main paper.}
\label{tab:query-examples}
\vspace{-2mm}
\renewcommand{\arraystretch}{1.15}
\begin{tabularx}{\textwidth}{@{}p{2.1cm}X@{}}
\toprule
Type & Query\\
\midrule
\multicolumn{2}{@{}l}{\textit{Window-based selection}}\\
Full containment & At the intersection with QDOBA on the left and Citizens Bank on the right, consider the window after \exE{the orange dump truck disappears off the right edge} and before \exE{both overhead signals turn green}. Give a separate first-to-last-visible interval for every \exT{vehicle} \exA{crossing the foreground intersection from right to left} whose entire visible passage falls within that window.\\
Overlap retrieval & Opposite The Capital Grille, follow \exT{the woman carrying a large black shopping bag beside the man in a blue hoodie}. Which of her \exA{visible rightward passes} overlap \exE{the brown-hatted man's leftward foreground passage}? Give each whole pass, including any portion outside his passage.\\
Onset selection & Follow the dark SUV overtaken by the orange coupe near the double-decker bus stop, then identify \exT{the bus that later pulls ahead on that SUV's left}. Which complete \exA{junction visits} by the bus begin after \exE{the SUV leaves the junction area beside the stop} but before \exE{it enters the next signal-controlled junction}? Return each selected visit in full.\\
Boundary straddling & Near Fashion Show, which \exA{continuous appearance} of \exT{a dark pickup at the left edge} begins before \exE{the silver Ford sedan on the silver Honda's right draws its rear ahead of the Honda's rear} and ends afterward? Give the whole visible appearance, including partial views at the edge.\\
Window coverage & Opposite the later Luxor exit, which \exT{tall white vehicle} \exA{remains parked} throughout the period from \exE{the pale-T-shirted man first appearing beside the STOP sign} until \exE{the runner steps onto the curved sidewalk}? Return the vehicle's whole visible stationary interval, from its first appearance to its last.\\
\midrule
\multicolumn{2}{@{}l}{\textit{Ordinal selection}}\\
Ordinal selection & At the first Flamingo intersection stop, after \exE{the articulated bus has disappeared to the left}, select \exT{the second orange vehicle} to \exA{enter the image while crossing from left to right}. What is its entire visible passage, including partial appearances at the image edges?\\
\midrule
\multicolumn{2}{@{}l}{\textit{State composition}}\\
Intersection & At the entrance beside Waldorf Astoria, follow \exT{the sensor-roof white minivan} into the curved lane toward Aria. Return the interval during \exA{its visible right turn} when \exA{the boulevard's overhead straight-ahead traffic signals are yellow}.\\
Union & At the covered entrance, identify \exT{the gray SUV approached by two women from opposite sides}. Return the merged intervals during which \exA{at least one of its two rear passenger doors is open}.\\
Difference & Find \exT{the white minivan beside the white sedan where rolling suitcases are unloaded under the canopy}. Return the intervals when \exA{its front driver's door is open}, removing any time when \exA{its rear hatch is also open}.\\
\midrule
\multicolumn{2}{@{}l}{\textit{Referent event}}\\
Referent event & Identify \exT{the silver sedan traveling to the right of the white SUNBUGGY shuttle} \exE{as they pass the Travelodge sign}. When is that same sedan visibly \exA{following the right-curving slip lane beside Walgreens}, with the raised concrete island to its left?\\
\bottomrule
\end{tabularx}
\vspace{-3mm}
\end{table*}

\vspace{-4mm}
\paragraph{Ordinal selection.}
This type returns the $k$-th qualifying occurrence, such as the second orange vehicle to enter the view while crossing from left to right after an articulated bus leaves it.

\vspace{-4mm}
\paragraph{State composition.}
These types return the intervals in which a combination of two conditions holds.
\textit{Intersection} requires both, such as a minivan turning right while the overhead signals are yellow.
\textit{Union} requires at least one and merges the result, such as either rear passenger door of an SUV being open.
\textit{Difference} requires the first without the second, such as a minivan's driver's door being open while its rear hatch is not.

\vspace{-4mm}
\paragraph{Referent event.}
These queries identify the target through an observed event and return all occurrences of its activity.
For example, a silver sedan is identified by its position next to a shuttle as they pass the Travelodge sign, and the query asks when that sedan follows a slip lane.

\section{Additional Dataset Statistics}
\label{sec:supp-dataset-stats}
\begin{figure*}[t]
\centering
\includegraphics[width=\textwidth]{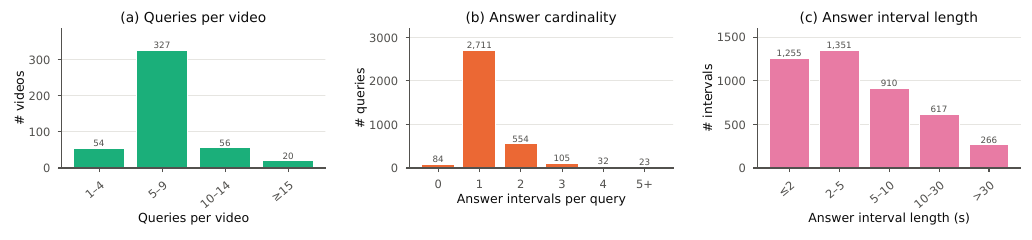}
\vspace{-5mm}
\caption{\textbf{Additional dataset statistics of \bench.} Same 3,509 queries over 457 videos as in Fig.~4 of the main paper. (a) Queries per video. (b) Number of answer intervals per query. (c) Length $e-s$ of answer intervals $[s,e]$.}
\label{fig:dataset-stats-supp}
\end{figure*}

As shown in Fig.~\ref{fig:dataset-stats-supp}, most videos contain 5 to 9 queries, and 20.8\% of the non-empty answers contain two or more intervals, up to eight.
Queries contain 66.3 words on average, with a median of 65 and a range of 23 to 141, and 3.1 sentences on average.
The 3,509 queries use 4,260 distinct words, and no two queries share the same text.
The camera vehicle drives 981.9\,km in total across the 457 videos, with a median of 1.70\,km and a maximum of 13.8\,km per video, and 36 videos exceed 5\,km.
By city, the videos cover 743.6\,km in Las Vegas, 87.7\,km in Boston, 95.7\,km in Pittsburgh, and 54.8\,km in Singapore.

\begin{table*}[t]
\centering\footnotesize
\caption{\textbf{Full quantitative comparison of models on \bench.} This table extends the main comparison with eight models and two trivial baselines, which return the same answer for every query without the video. All models receive the video and the map, and the human reference uses a 200-query subset. Interval-level metrics are averaged over positive queries. Viol.\ denotes the fraction of predicted intervals on full-containment queries that fall outside the event window. The best and second-best model scores are in \textbf{bold} and \underline{underlined}, respectively.}
\label{tab:benchmark-results-full}
\vspace{-3mm}
\setlength{\tabcolsep}{4.5pt}
\renewcommand{\arraystretch}{0.95}
\begin{tabular}{@{}lccrrrrrr@{}}
\toprule
{[\%]} & & & \multicolumn{2}{c}{Query level$\uparrow$} & \multicolumn{3}{c}{Interval level$\uparrow$} & Window\\
\cmidrule(lr){4-5}\cmidrule(lr){6-8}\cmidrule(l){9-9}
Model / condition & \#Params. & Frames & GAcc@0.5 & GAcc@0.75 & mIoU & F1@0.5 & F1@0.75 & Viol.$\downarrow$\\
\midrule
Human (subset) & -- & 1 FPS & 89.00 & 85.00 & 89.40 & 93.23 & 89.57 & --\\
\midrule
\multicolumn{9}{@{}l}{\textit{Trivial baselines}}\\
Always empty & -- & -- & 2.39 & 2.39 & 0.00 & 0.00 & 0.00 & --\\
Whole video as one interval & -- & -- & 0.00 & 0.00 & 2.41 & 0.04 & 0.00 & 100.00\\
\midrule
\multicolumn{9}{@{}l}{\textit{Proprietary MLLMs}}\\
Claude Fable 5.2~[1] & -- & 1 FPS & \textbf{48.19} & \textbf{29.75} & \textbf{49.86} & \textbf{55.70} & \textbf{34.60} & 13.55\\
Claude Opus 5.5~[2] & -- & 1 FPS & 32.03 & 19.01 & 33.30 & 37.59 & 22.40 & 18.93\\
GPT-6 Astra~[44] & -- & 1 FPS & \underline{40.15} & \underline{28.56} & \underline{40.08} & \underline{44.69} & \underline{32.18} & \underline{11.13}\\
GPT-6.1 Sol~[45] & -- & 1 FPS & 36.99 & 23.48 & 36.87 & 41.74 & 27.68 & \textbf{10.68}\\
\midrule
\multicolumn{9}{@{}l}{\textit{Open-source MLLMs}}\\
Qwen3.5~[49] & 122B-A10B & 1 FPS & 12.40 & 4.87 & 14.76 & 14.81 & 5.36 & 69.74\\
Qwen3.5~[49] & 9B & 1 FPS & 8.95 & 3.65 & 11.99 & 10.61 & 3.85 & 76.14\\
Qwen3.5~[49] & 4B & 1 FPS & 7.95 & 2.79 & 10.78 & 9.94 & 3.08 & 71.01\\
Qwen3-VL~[75] & 32B & 1 FPS & 8.52 & 3.68 & 11.20 & 10.10 & 3.96 & 72.36\\
Qwen3-VL~[75] & 8B & 1 FPS & 4.84 & 2.48 & 5.35 & 4.44 & 1.44 & 79.12\\
Qwen3-VL~[75] & 4B & 1 FPS & 3.59 & 1.65 & 4.31 & 3.80 & 1.12 & 84.20\\
InternVL3.5~[56] & 38B & 64 & 5.76 & 1.97 & 9.65 & 7.24 & 2.12 & 78.95\\
InternVL3.5~[56] & 8B & 64 & 3.39 & 1.14 & 6.56 & 4.68 & 0.99 & 76.74\\
InternVL3~[78] & 14B & 64 & 3.73 & 1.37 & 7.14 & 4.49 & 1.14 & 81.40\\
InternVL3~[78] & 8B & 64 & 2.45 & 0.66 & 5.71 & 3.40 & 0.84 & 80.04\\
Gemma-4~[15] & 12B & 64 & 4.73 & 2.45 & 5.85 & 4.31 & 1.29 & 79.74\\
LLaVA-Video~[72] & 72B & 64 & 3.28 & 1.34 & 5.55 & 4.10 & 1.22 & 81.26\\
Eagle2.5~[76] & 8B & 1 FPS & 2.48 & 0.74 & 4.44 & 3.40 & 0.92 & 90.75\\
\midrule
\multicolumn{9}{@{}l}{\textit{Temporal-grounding models}}\\
TimeLens2-8B~[73] & 8B & 1 FPS & 8.95 & 2.76 & 14.90 & 10.39 & 3.31 & 90.61\\
TimeLens-8B~[69] & 8B & 1 FPS & 7.72 & 2.39 & 13.46 & 9.09 & 2.84 & 91.69\\
CycleGRPO-OMTG-4B~[71] & 4B & 1 FPS & 7.92 & 2.39 & 12.52 & 9.72 & 2.90 & 88.73\\
Time-R1-7B~[57] & 7B & 512 & 0.54 & 0.09 & 2.33 & 0.77 & 0.16 & 98.15\\
UniVTG~[77] & 164M & 0.5 FPS & 0.48 & 0.14 & 2.11 & 0.55 & 0.15 & 99.36\\
VideoChat-R1.5-7B~[63] & 7B & 512 & 0.03 & 0.00 & 15.88 & 1.51 & 0.23 & 94.06\\
\bottomrule
\end{tabular}
\par\smallskip
\begin{minipage}{\textwidth}
\end{minipage}
\end{table*}

\section{4D Scene Graph Construction}
\label{sec:supp-scene-graph}
A generator that sees only the video cannot check which entity is meant or when an event occurs, so its queries may be ambiguous and their answers unverifiable.
Following scene-graph-based question generation~[23, 17, 48], we therefore gave the generator a 4D scene graph that maintained entity identities and recorded their time-dependent states and relations with visual evidence, while the solver and all evaluated models received only the video and map.

\paragraph{Entities and relations.}
We obtained object tracks, 3D boxes, velocities, ego poses, camera calibration, and HD-map elements from nuPlan.
Each entity kept its database track token, so camera observations of the same track shared one identity within a recording.
Object positions were assigned to HD-map polygons to obtain road, intersection, crossing, and other zone memberships, and OSM names and points of interest added geographic context.
Moving and stopped states and spatial relations were computed from the annotations with geometric rules.
Ego--object relations used planar distance, bearing, heading difference, and distance change, and included approaching, receding, following, leading, and stopped-near.
Object--object relations used speed, heading agreement, and distance variation to distinguish co-stopped, co-moving, converging, diverging, crossing-path, and near relations.
Each relation was stored as a temporal interval, and short gaps were merged.

\vspace{-4mm}
\paragraph{Visual attributes.}
For each projected track, we selected up to two images by projected position, size, truncation, and depth, and GPT-6.1 Sol reviewed the crops.
The review recorded whether the object matched the projected track and marked each attribute as observed, uncertain, not visible, or not applicable.
Appearance labels, such as color and clothing, were tied to the selected image.
To assess their quality, we manually inspected 1,000 randomly sampled attributes and found them to be appropriate descriptions of the corresponding objects.

\vspace{-4mm}
\paragraph{Image support and query generation.}
Camera-linked records were built at the native CAM\_F0 image rate of about $10$\,Hz by projecting the nearest LiDAR annotation into each image.
A relation was linked to an image only when its objects projected into the image within the relation interval.
The $1$\,FPS input used the image nearest each integer second.
World-graph events, such as track appearance and signal changes, supplied candidates for query construction.
The generator grounded targets, boundary events, and answer intervals from graph records and images, and the verifier checked the proposed queries and intervals against this evidence.

\section{Quality Control}
\label{sec:supp-quality}

\paragraph{Quality criteria.}
We manually checked the queries against four criteria.
Grounding requires the referenced entities, locations, and events to appear in the video and map.
Uniqueness requires a single interpretation of the query.
Answerability requires the answer to be determinable from the video and map alone.
GT correctness requires the GT to list every qualifying interval with correct boundaries.

\paragraph{GT verification.}
To assess the reliability of the GT annotations, two annotators manually verified 200 queries in detail.
Unlike the human evaluation in Sec.~\ref{sec:supp-human-evaluation}, the annotators had access to the GT during verification.
For each query, both annotators independently reviewed the corresponding video and annotated all temporal intervals that they judged to satisfy the query.
The resulting annotations represent individual judgments rather than corrections to the GT.
Thus, a disagreement does not necessarily indicate a GT error.
We compared each annotator's interval sets with the GT using the matching rule described in Sec.~\ref{sec:supp-metrics} and averaged the results across the two annotators.
The GT and human annotations agreed on 96.5\% and 93.3\% of the queries at tIoU thresholds of 0.5 and 0.75, respectively, with an mIoU of 93.0\%.

\paragraph{Inter-annotator agreement.}
To assess the consistency of human judgments, we also compared the interval sets of the two annotators using the same matching rule.
The annotators agreed on 93.0\% and 88.0\% of the queries at the respective thresholds, with an mIoU of 92.2\%.
We further measured whether the two annotators reached the same outcome for each query, namely whether the GT matched the annotator's interval set.

\paragraph{Agreement on verification outcomes.}
We additionally assessed whether the annotators agreed on whether their annotations matched the GT.
We report Gwet's AC1, a chance-corrected coefficient, because Cohen's $\kappa$ is sensitive to imbalanced outcomes and the GT matched the interval sets of both annotators on most queries.
The outcomes were identical on 93.0\% and 89.5\% of the queries at the respective thresholds, with AC1 values of 0.925 and 0.880. These results support the reliability of the GT annotations.

\begin{table*}[t]
\centering\footnotesize
\caption{\textbf{Grounding accuracy by query type for all evaluated models.} GAcc@0.5 for each query type in Table~\ref{tab:query-taxonomy}, with models as in Table~\ref{tab:benchmark-results-full}. \textbf{Bold} and \underline{underline} mark the best and second-best scores.}
\label{tab:category-results}
\vspace{-3mm}
\setlength{\tabcolsep}{4pt}
\begin{tabular}{@{}lrrrrrrrrrr@{}}
\toprule
{[\%]} & \multicolumn{5}{c}{Window-based selection} & \multicolumn{1}{c}{Ordinal} & \multicolumn{3}{c}{State composition} & \multicolumn{1}{c}{Referent}\\
\cmidrule(lr){2-6}\cmidrule(lr){7-7}\cmidrule(lr){8-10}\cmidrule(lr){11-11}
Model & \shortstack{Full\\containment} & \shortstack{Overlap\\retrieval} & \shortstack{Onset\\selection} & \shortstack{Boundary\\straddling} & \shortstack{Window\\coverage} & \shortstack{Ordinal\\selection} & \shortstack{Intersection} & \shortstack{Union} & \shortstack{Difference} & \shortstack{Referent\\event}\\
\# queries & 626 & 518 & 420 & 318 & 311 & 333 & 429 & 53 & 112 & 389\\
\midrule
\multicolumn{11}{@{}l}{\textit{Proprietary MLLMs}}\\
Claude Fable 5.2~[1] & \textbf{35.5} & \textbf{38.2} & \textbf{35.7} & \textbf{55.0} & \textbf{71.7} & \textbf{55.6} & \textbf{44.8} & \underline{54.7} & \textbf{58.9} & \textbf{64.5}\\
GPT-6 Astra~[44] & \underline{29.7} & \underline{28.0} & \underline{33.6} & \underline{39.9} & 41.8 & \underline{50.8} & \underline{41.5} & \textbf{58.5} & 54.5 & \underline{62.0}\\
GPT-6.1 Sol~[45] & 23.6 & 25.3 & 26.7 & 38.7 & 42.8 & 47.1 & 40.8 & 49.1 & \underline{58.0} & 58.6\\
Claude Opus 5.5~[2] & 20.6 & 20.7 & 23.6 & 38.1 & \underline{53.1} & 40.8 & 27.0 & 28.3 & 41.1 & 48.8\\
\midrule
\multicolumn{11}{@{}l}{\textit{Open-source MLLMs}}\\
Qwen3-VL-4B~[75] & 6.1 & 1.0 & 4.0 & 2.8 & 2.3 & 1.8 & 4.0 & 5.7 & 1.8 & 5.7\\
Qwen3-VL-8B~[75] & 8.1 & 1.2 & 3.1 & 5.3 & 4.8 & 5.4 & 4.2 & 3.8 & 8.0 & 5.4\\
Qwen3.5-4B~[49] & 6.7 & 3.7 & 5.0 & 8.8 & 13.5 & 9.9 & 8.6 & 7.5 & 8.9 & 11.1\\
Qwen3-VL-32B~[75] & 7.2 & 4.4 & 4.8 & 9.7 & 13.8 & 7.5 & 9.1 & 11.3 & 12.5 & 13.6\\
Qwen3.5-9B~[49] & 7.5 & 3.7 & 6.9 & 8.8 & 19.0 & 10.2 & 8.9 & 11.3 & 8.9 & 11.3\\
Qwen3.5-122B-A10B~[49] & 7.0 & 6.2 & 7.9 & 13.5 & 24.1 & 15.0 & 14.9 & 15.1 & 16.1 & 17.5\\
InternVL3.5-38B~[56] & 4.5 & 3.3 & 2.6 & 7.5 & 16.1 & 3.6 & 6.1 & 7.5 & 4.5 & 6.4\\
LLaVA-Video-72B~[72] & 4.6 & 2.9 & 1.9 & 4.4 & 3.9 & 3.0 & 3.0 & 1.9 & 1.8 & 2.8\\
InternVL3.5-8B~[56] & 5.0 & 1.5 & 1.2 & 4.1 & 7.1 & 2.1 & 3.3 & 1.9 & 1.8 & 4.1\\
InternVL3-8B~[78] & 2.9 & 1.9 & 1.9 & 3.5 & 3.9 & 2.1 & 2.1 & 1.9 & 2.7 & 1.8\\
InternVL3-14B~[78] & 6.1 & 2.5 & 1.4 & 4.7 & 8.4 & 1.8 & 3.7 & 1.9 & 2.7 & 1.8\\
Gemma-4-12B~[15] & 10.1 & 2.1 & 4.5 & 2.2 & 6.8 & 2.7 & 3.7 & 1.9 & 1.8 & 4.4\\
Eagle2.5-8B~[76] & 2.9 & 1.2 & 1.7 & 0.9 & 3.2 & 2.7 & 3.0 & 1.9 & 2.7 & 4.4\\
\midrule
\multicolumn{11}{@{}l}{\textit{Temporal-grounding models}}\\
TimeLens2-8B~[73] & 4.0 & 6.2 & 5.0 & 13.8 & 28.9 & 7.8 & 7.0 & 7.5 & 5.4 & 9.3\\
TimeLens-8B~[69] & 3.7 & 5.6 & 3.3 & 10.7 & 25.4 & 8.7 & 5.1 & 5.7 & 5.4 & 8.2\\
CycleGRPO-OMTG-4B~[71] & 4.2 & 5.4 & 3.1 & 12.3 & 18.6 & 7.8 & 7.7 & 13.2 & 5.4 & 10.8\\
Time-R1-7B~[57] & 0.3 & 1.0 & 0.0 & 0.9 & 1.6 & 0.0 & 0.2 & 1.9 & 0.9 & 0.3\\
VideoChat-R1.5-7B~[63] & 0.0 & 0.0 & 0.0 & 0.0 & 0.0 & 0.0 & 0.2 & 0.0 & 0.0 & 0.0\\
UniVTG~[77] & 0.2 & 1.0 & 0.0 & 0.6 & 2.3 & 0.0 & 0.2 & 0.0 & 0.0 & 0.3\\
\bottomrule
\end{tabular}
\end{table*}

\section{Evaluation Metric Definitions}
\label{sec:supp-metrics}
This section gives the formal definitions of the metrics in Sec.~3.4 of the main paper.
Since ground-truth (GT) endpoints were annotated at integer 1\,FPS timestamps, we computed the temporal IoU (tIoU) over inclusive sample sets.
For an interval $I=[s,e]$, let $S(I)=\{s,s+1,\ldots,e\}$.
The tIoU is defined as
\begin{equation}
\mathrm{tIoU}(I,J)=
\frac{|S(I)\cap S(J)|}{|S(I)\cup S(J)|}.
\end{equation}
This definition also supports single-sample intervals $[t,t]$.
For each query $q$, let $\mathcal G_q$ and $\hat{\mathcal G}_q$ denote the sets of $N_q$ GT and $\hat N_q$ predicted intervals, respectively.
We matched predicted and GT intervals one-to-one using maximum bipartite matching with a tIoU threshold $\theta$, yielding $\mathrm{TP}_q$ matched pairs.
A query is positive if $N_q\geq 1$ and negative otherwise.
GAcc@$\theta$ considers a positive query correct only if $\mathrm{TP}_q=N_q=\hat N_q$, and a negative query correct only if the model explicitly returns an empty set.
For positive queries, mIoU and F1 are defined as
\begin{equation}
\mathrm{mIoU}_q=\frac{1}{N_q}\sum_{g\in\mathcal G_q}
\max_{\hat g\in\hat{\mathcal G}_q}\mathrm{tIoU}(\hat g,g),
\end{equation}
\begin{equation}
\mathrm{F1@}\theta_q=\frac{2\,\mathrm{TP}_q}{N_q+\hat N_q}.
\end{equation}
Both metrics were macro-averaged across positive queries.
Abstentions received zero on all metrics.
For full-containment queries, we also reported the fraction of predicted intervals outside the event window $W_q$.

\section{Model Implementation Details}
\label{sec:completed-baselines}

All evaluated models receive the video frames and the map $M$ as an image, which contains HD-map elements and OpenStreetMap points of interest.
Open-source MLLMs and temporal-grounding models follow their official implementations and released checkpoints, with the official FP8 release for Qwen3.5-122B-A10B.
The Frames column of Table~\ref{tab:benchmark-results-full} lists the sampling budget of each model, following PerceptionComp~[36].
For open-source MLLMs, the 1\,FPS condition uses every frame when the video fits in the context and otherwise as many uniformly sampled frames as fit, and the 64-frame condition takes the center frame of each of 64 equal segments.
Model outputs are parsed into integer-second intervals, and invalid outputs are scored as incorrect.

\section{Additional Quantitative Results}
\label{sec:supp-quantitative}
\subsection{Full Model Comparison}
\label{sec:supp-full-results}
Table~\ref{tab:benchmark-results-full} shows the quantitative comparison of all evaluated models on \bench.
It extends the main comparison with eight models and two trivial baselines.
The added models are Qwen3.5-4B, Qwen3-VL-32B, Qwen3-VL-8B, Qwen3-VL-4B, InternVL3-14B, InternVL3-8B, Eagle2.5-8B, and UniVTG.

\subsection{Results by Query Type}
\label{sec:supp-query-type}
Table~\ref{tab:category-results} reports GAcc@0.5 by query type for all models in Table~\ref{tab:benchmark-results-full}. Full containment, overlap retrieval, and onset selection were the three lowest-scoring query types for all four proprietary models and for four of the six Qwen models.
All three depend on how an occurrence relates to the window boundaries, so judging boundaries relative to another event appears to be a main difficulty. 

\section{Human Evaluation}
\label{sec:supp-human-evaluation}
\begin{table}[!tb]
\centering\footnotesize
\caption{\textbf{Human--model comparison on a 200-query subset.} All three rows use the same queries and original GT. Metrics follow Table~2 of the main paper.}
\label{tab:human-subset}
\setlength{\tabcolsep}{4pt}
\resizebox{\columnwidth}{!}{%
\begin{tabular}{@{}lrrrrr@{}}
\toprule
{[\%]} & \multicolumn{2}{c}{Query level$\uparrow$} & \multicolumn{3}{c}{Interval level$\uparrow$}\\
\cmidrule(lr){2-3}\cmidrule(l){4-6}
Model & GAcc@0.5 & GAcc@0.75 & mIoU & F1@0.5 & F1@0.75\\
\midrule
Human & 89.00 & 85.00 & 89.40 & 93.23 & 89.57\\
\midrule
Claude Fable 5.2~[1] & 39.50 & 22.50 & 50.54 & 57.04 & 32.91\\
GPT-6 Astra~[44] & 31.50 & 18.50 & 38.11 & 42.69 & 26.11\\
\bottomrule
\end{tabular}%
}
\end{table}

The human reference is the average performance of two human annotators on 200 queries. 
Unlike the GT verification in Sec.~\ref{sec:supp-quality}, the annotators were not shown the GT and provided the answer intervals as start--end pairs, with an empty set allowed when no occurrence satisfied the query.
We evaluated their answers against the original GT with the same metrics as the model evaluation. The model predictions were restricted to the same queries for comparison. Table~\ref{tab:human-subset} reports all five metrics for the human annotators, GPT-6 Astra, and Claude Fable 5.2.
The human annotators achieved 89.0\% GAcc@0.5 and 85.0\% GAcc@0.75, whereas Fable reached 39.5\% and 22.5\% on the same queries.
The gap widened at the stricter threshold, where the human accuracy decreased by 4.0 points and that of Fable by 17.0 points.
The queries are thus answerable from the video and map, yet remain difficult for current MLLMs, especially when the boundaries must be precise.

\section{Additional Analyses}
\label{sec:supp-additional-analyses}
\subsection{Frame Budget}
\label{sec:supp-open-weight-details}
\begin{table}[!tb]
\centering\footnotesize
\caption{\textbf{Frame-budget comparison.} Results with video and map inputs, using 1\,FPS input or 64 uniformly sampled frames.}
\label{tab:frame-budget}
\vspace{-3mm}
\setlength{\tabcolsep}{2.6pt}
\resizebox{\columnwidth}{!}{%
\begin{tabular}{@{}lrrrrrr@{}}
\toprule
{[\%]} & \multicolumn{3}{c}{1\,FPS} & \multicolumn{3}{c}{64 frames}\\
\cmidrule(lr){2-4}\cmidrule(l){5-7}
Model & GAcc@0.5 & mIoU & F1@0.5 & GAcc@0.5 & mIoU & F1@0.5\\
\midrule
Qwen3-VL-32B~[75] & 8.52 & 11.20 & 10.10 & 5.36 & 8.33 & 6.22\\
Qwen3.5-122B-A10B~[49] & 12.40 & 14.76 & 14.81 & 6.93 & 10.09 & 7.97\\
Qwen3-VL-4B~[75] & 3.59 & 4.31 & 3.80 & 2.99 & 3.69 & 2.81\\
Qwen3.5-4B~[49] & 7.95 & 10.78 & 9.94 & 4.73 & 7.66 & 6.02\\
InternVL3.5-38B~[56] & -- & -- & -- & 5.76 & 9.65 & 7.24\\
LLaVA-Video-72B~[72] & -- & -- & -- & 3.28 & 5.55 & 4.10\\
InternVL3.5-8B~[56] & -- & -- & -- & 3.39 & 6.56 & 4.68\\
InternVL3-8B~[78] & -- & -- & -- & 2.45 & 5.71 & 3.40\\
InternVL3-14B~[78] & -- & -- & -- & 3.73 & 7.14 & 4.49\\
Gemma-4-12B~[15] & 2.37 & 3.35 & 2.36 & 4.73 & 5.85 & 4.31\\
Eagle2.5-8B~[76] & 2.48 & 4.44 & 3.40 & 1.45 & 2.31 & 1.87\\
\bottomrule
\end{tabular}%
}
\end{table}

Table~\ref{tab:frame-budget} shows that reducing the input from 1\,FPS to 64 frames lowered GAcc@0.5 from 12.40\% to 6.93\% for Qwen3.5-122B-A10B and from 8.52\% to 5.36\% for Qwen3-VL-32B. With fewer frames, these models answered more positive queries with the empty set, 17.8\% instead of 7.2\% and 11.4\% instead of 6.9\%. Qwen3-VL-4B and Qwen3.5-4B also decreased from 3.59\% to 2.99\% and from 7.95\% to 4.73\% with 64 frames. Gemma-4-12B achieved 4.73\% GAcc@0.5 with 64 frames, 3.22\% with 512 uniformly sampled frames, and 2.37\% with 1\,FPS input. Eagle2.5-8B improved from 1.45\% with 64 frames to 2.48\% with 1\,FPS input. InternVL3.5-38B achieved 5.76\% with 64 frames and 5.96\% with 128 frames, and InternVL3.5-8B achieved 3.39\% and 3.45\%.
At 64 frames, a 20-min video is sampled about once every 19\,s, whereas 59.2\% of the answer intervals last at most 5\,s, so short occurrences can fall between frames.
The rise in empty answers is consistent with such missed occurrences.
Gemma-4-12B and the InternVL3.5 models did not benefit from more frames, which points to difficulty with long inputs rather than frame coverage.

\subsection{Input Conditions}
\label{sec:supp-input-conditions}
\begin{table}[!tb]
\centering\footnotesize
\definecolor{dgain}{HTML}{1B7F4F}
\definecolor{dloss}{HTML}{C0392B}
\caption{\textbf{Quantitative comparison of input conditions on a 300-query subset.} Video \& Map is the default input, and w/ GT 4DSG adds the ground-truth 4D scene graph.}
\label{tab:input-conditions-full}
\vspace{-3mm}
\setlength{\tabcolsep}{2.5pt}
\begin{tabular}{@{}lllll@{}}
\toprule
{[\%]} & \multicolumn{2}{c}{Query level$\uparrow$} & \multicolumn{2}{c}{Interval level$\uparrow$}\\
\cmidrule(lr){2-3}\cmidrule(l){4-5}
Condition & GAcc@0.5 & GAcc@0.75 & mIoU & F1@0.5\\
\midrule
\multicolumn{5}{@{}l}{\textit{GPT-6 Astra~[44]}}\\
Video \& Map & 44.7 & 31.3 & 44.6 & 49.2\\
w/o Map & 41.3\,{\scriptsize\textcolor{dloss}{$-$3.3}} & 29.7\,{\scriptsize\textcolor{dloss}{$-$1.7}} & 42.0\,{\scriptsize\textcolor{dloss}{$-$2.6}} & 47.0\,{\scriptsize\textcolor{dloss}{$-$2.2}}\\
w/ GT 4DSG & 73.0\,{\scriptsize\textcolor{dgain}{+28.3}} & 53.7\,{\scriptsize\textcolor{dgain}{+22.3}} & 62.3\,{\scriptsize\textcolor{dgain}{+17.7}} & 74.6\,{\scriptsize\textcolor{dgain}{+25.4}}\\
\midrule
\multicolumn{5}{@{}l}{\textit{Claude Fable 5.2~[1]}}\\
Video \& Map & 49.0 & 31.7 & 50.5 & 55.9\\
w/o Map & 46.7\,{\scriptsize\textcolor{dloss}{$-$2.3}} & 29.3\,{\scriptsize\textcolor{dloss}{$-$2.3}} & 48.4\,{\scriptsize\textcolor{dloss}{$-$2.1}} & 52.5\,{\scriptsize\textcolor{dloss}{$-$3.4}}\\
w/ GT 4DSG & 74.7\,{\scriptsize\textcolor{dgain}{+25.7}} & 54.7\,{\scriptsize\textcolor{dgain}{+23.0}} & 66.1\,{\scriptsize\textcolor{dgain}{+15.6}} & 78.5\,{\scriptsize\textcolor{dgain}{+22.6}}\\
\bottomrule
\end{tabular}
\end{table}

\begin{table}[!tb]
\centering\footnotesize
\definecolor{dgain}{HTML}{1B7F4F}
\definecolor{dloss}{HTML}{C0392B}
\caption{\textbf{GAcc@0.5 by geographic type with and without the map.} Results on the 300-query subset of Table~\ref{tab:input-conditions-full}, which contains 60 local, 129 road-layout, and 111 cross-location queries. Small colored numbers denote the difference from Video \& Map, computed before rounding.}
\label{tab:input-conditions-geo}
\vspace{-3mm}
\setlength{\tabcolsep}{5pt}
\begin{tabular}{@{}llll@{}}
\toprule
{[\%]} & Local & Road-layout & Cross-location\\
\midrule
\multicolumn{4}{@{}l}{\textit{GPT-6 Astra~[44]}}\\
Video \& Map & 55.0 & 49.6 & 33.3\\
w/o Map & 55.0\,{\scriptsize\textcolor{gray}{$\pm$0.0}} & 43.4\,{\scriptsize\textcolor{dloss}{$-$6.2}} & 31.5\,{\scriptsize\textcolor{dloss}{$-$1.8}}\\
\midrule
\multicolumn{4}{@{}l}{\textit{Claude Fable 5.2~[1]}}\\
Video \& Map & 48.3 & 53.5 & 44.1\\
w/o Map & 55.0\,{\scriptsize\textcolor{dgain}{+6.7}} & 48.1\,{\scriptsize\textcolor{dloss}{$-$5.4}} & 40.5\,{\scriptsize\textcolor{dloss}{$-$3.6}}\\
\bottomrule
\end{tabular}
\end{table}

As shown in Table~\ref{tab:input-conditions-full}, both the map and the scene graph improved grounding.
The comparison uses a 300-query subset with 30 queries from each of the 10 query types and evenly distributed video durations.

\paragraph{Map.}
Removing the map reduced GAcc@0.5 by only 3.3 points for Astra and 2.3 points for Fable.
In construction, the map was essential, since removing it from FiRM reduced the share of cross-location queries from 35.5\% to 4.4\% in Table~4 of the main paper.
The map thus defines where the queried events occur, but the models gained little from receiving it as an image beside the video.
Table~\ref{tab:input-conditions-geo} divides this result by the geographic types of Sec.~3.1 of the main paper.
Removing the map reduced GAcc@0.5 most on road-layout queries, by 6.2 and 5.4 points, and less on cross-location queries, by 1.8 and 3.6 points, although these queries depend most on the map.
The models may therefore use the map mainly to read the road layout around the camera rather than to relate locations visited at different times.
This gap suggests that relating map locations to what the camera observes over time remains difficult for current MLLMs, and that providing the map alone does not lead to its integration with the video.

\paragraph{4D scene graph.}
Adding the GT 4D scene graph raised GAcc@0.5 by 28.3 and 25.7 points, to 73.0\% and 74.7\%, respectively, and the interval-level metrics followed the same trend.
The graph explicitly represents entity identities, states, and relations, which lowers the perception burden.
About a quarter of the queries remained unsolved, and GAcc@0.75 reached only 53.7\% and 54.7\%.
While the graph records entities and relations throughout the drive, each query requires only a small subset of this information.
Providing a structured external memory is therefore not enough to solve the task.
Models also need to retrieve the evidence relevant to each query and to reason compositionally over it.

\subsection{Video Duration}
\label{sec:supp-video-duration}
\begin{figure}[!tb]
\centering
\includegraphics[width=\columnwidth]{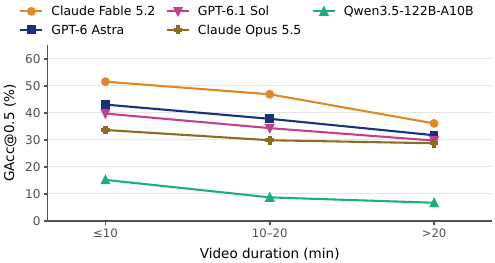}
\vspace{-6mm}
\caption{\textbf{GAcc@0.5 [\%] by video duration.} The five models are Claude Fable 5.2~[1], GPT-6 Astra~[44], GPT-6.1 Sol~[45], Claude Opus 5.5~[2], and Qwen3.5-122B-A10B~[49].}
\label{fig:duration-results}
\end{figure}

Fig.~\ref{fig:duration-results} shows GAcc@0.5 by video duration.
GAcc@0.5 decreased with video duration for all five models.
Fable achieved 51.6\% on videos of at most 10\,min and 36.1\% on videos longer than 20\,min.
Astra decreased from 43.1\% to 31.7\%, and Qwen3.5-122B-A10B from 15.2\% to 6.7\%.
The decrease remained when single-interval and multi-interval answers were evaluated separately, with Fable decreasing from 58.2\% to 43.9\% and from 26.5\% to 13.8\%, respectively.
Answer position had little effect.
On videos longer than 20\,min, Fable achieved 36.5\% when the first answer interval started within the first 10\,min and 36.3\% when it started later.
Among the four selection categories, ordinal selection showed the largest decrease for all four proprietary models, by 19.6 to 25.1 points.
Since every qualifying occurrence must be returned, a model has to inspect the whole video even when the first answer appears early.
Ordinal selection also requires tracking occurrences from the start of the video, which may explain its larger decrease.

\begin{table}[!tb]
\centering\footnotesize
\caption{\textbf{Grounding accuracy by the number of GT intervals.} GAcc@0.5 of all evaluated models for queries with no GT interval, one, two, and three or more. \textbf{Bold} and \underline{underline} mark the best and second-best scores.}
\label{tab:ngt-results}
\vspace{-3mm}
\setlength{\tabcolsep}{5pt}
\begin{tabular}{@{}lrrrr@{}}
\toprule
{[\%]} & \multicolumn{4}{c}{Number of GT intervals}\\
\cmidrule(l){2-5}
Model & 0 & 1 & 2 & $\geq$3\\
\# queries & 84 & 2{,}711 & 554 & 160\\
\midrule
\multicolumn{5}{@{}l}{\textit{Proprietary MLLMs}}\\
Claude Fable 5.2~[1] & 17.9 & \textbf{55.8} & \textbf{27.6} & 6.2\\
Claude Opus 5.5~[2] & 13.1 & 38.3 & 12.3 & 4.4\\
GPT-6 Astra~[44] & 16.7 & \underline{45.3} & \underline{27.1} & \textbf{10.6}\\
GPT-6.1 Sol~[45] & 1.2 & 42.2 & 25.6 & \underline{7.5}\\
\midrule
\multicolumn{5}{@{}l}{\textit{Open-source MLLMs}}\\
Qwen3.5-122B-A10B~[49] & 25.0 & 14.8 & 2.3 & 0.0\\
Qwen3.5-9B~[49] & 27.4 & 10.6 & 0.7 & 0.0\\
Qwen3.5-4B~[49] & 16.7 & 9.7 & 0.4 & 0.0\\
Qwen3-VL-32B~[75] & 17.9 & 10.3 & 0.7 & 0.0\\
Qwen3-VL-8B~[75] & \textbf{59.5} & 4.4 & 0.4 & 0.0\\
Qwen3-VL-4B~[75] & \underline{35.7} & 3.5 & 0.2 & 0.0\\
InternVL3.5-38B~[56] & 9.5 & 7.1 & 0.2 & 0.0\\
InternVL3.5-8B~[56] & 25.0 & 3.6 & 0.2 & 0.0\\
InternVL3-14B~[78] & 23.8 & 4.1 & 0.2 & 0.0\\
InternVL3-8B~[78] & 6.0 & 3.0 & 0.2 & 0.0\\
Gemma-4-12B~[15] & \textbf{59.5} & 4.2 & 0.2 & 0.0\\
LLaVA-Video-72B~[72] & 21.4 & 3.5 & 0.2 & 0.0\\
Eagle2.5-8B~[76] & 8.3 & 3.0 & 0.0 & 0.0\\
\midrule
\multicolumn{5}{@{}l}{\textit{Temporal-grounding models}}\\
TimeLens2-8B~[73] & 0.0 & 11.6 & 0.0 & 0.0\\
TimeLens-8B~[69] & 0.0 & 10.0 & 0.0 & 0.0\\
CycleGRPO-OMTG-4B~[71] & 0.0 & 10.1 & 0.7 & 0.0\\
Time-R1-7B~[57] & 0.0 & 0.7 & 0.0 & 0.0\\
UniVTG~[77] & 0.0 & 0.6 & 0.0 & 0.0\\
VideoChat-R1.5-7B~[63] & 0.0 & 0.0 & 0.0 & 0.0\\
\bottomrule
\end{tabular}
\end{table}

\subsection{Trivial Baselines}
Table~\ref{tab:benchmark-results-full} includes two baselines that return the same answer for every query without the video.
Always returning an empty set achieved 2.39\% GAcc@0.5, which equals the fraction of queries with no GT interval.
Returning the whole video as one interval achieved 0.00\%. On queries with one GT interval, the interval covers at most 37\% of its video, and queries with several intervals require as many predictions.
The low scores of both baselines show that answer priors alone do not solve the benchmark.

\subsection{Number of GT Intervals}
Table~\ref{tab:ngt-results} shows GAcc@0.5 by the number of GT intervals.
Among queries with at least one GT interval, every model scored highest on those with one interval, and accuracy dropped as more intervals were required.
Fable achieved 55.8\% with one interval, 27.6\% with two, and 6.2\% with three or more.
All open-source MLLMs and temporal-grounding models scored below 3\% on queries with two or more intervals.
Each additional interval must be found with correct boundaries, and missing any one of them makes the query incorrect.
The models thus often return only some of the qualifying occurrences.

\fi

\end{document}